\pdfoutput=1
\documentclass[10pt,twocolumn,letterpaper]{article}

\usepackage[pagenumbers]{cvpr}

\newcommand{\game}[1]{\textsc{#1}}

\definecolor{cvprblue}{rgb}{0.21,0.49,0.74}
\usepackage[pagebackref,breaklinks,colorlinks,allcolors=cvprblue]{hyperref}

\title{Cloning Atari Worlds: Learning Games in the Weights}

\author{
Zaishuo Xia$^{1}$ \quad Shawheen Naderi$^{1}$ \quad Weyl Lu$^{1}$ \quad Yubei Chen$^{1}$ \\[2pt]
$^{1}$University of California, Davis \\[2pt]
{\normalsize\url{https://sailab.ai/claws}}\vspace{-10pt}
}

\begin{document}
\maketitle
\begin{abstract}
Can a world model clone Atari games inside its weights faithfully enough to replace the original simulator? Such a clone would turn interaction data into a reusable environment for sustained play and policy learning. We introduce Cloning Atari Worlds (Claws), which learns neural game simulators from interaction data. Evaluation with agents unseen during world-model training covers 17,290 complete episodes across 26 Atari games, with episodes lasting up to 20,000 frames. Claws achieves 99.999\% exact next-state prediction accuracy across 119 million frames, with 93.4\% of complete episodes reproduced without a single incorrect state from the first frame to the last. Agents trained entirely within Claws transfer directly to the original games, matching the performance of agents trained in those games. The key is to commit predicted states to discrete values at every step. Correctly recovered states carry no residual approximation error into subsequent transitions, allowing models trained on single-step transitions to sustain exact rollouts for thousands of steps. These results demonstrate the feasibility of world cloning through learning and highlight its promise for building world models that can serve as simulators themselves.
\end{abstract}

\section{Introduction}
\label{sec:intro}

\begin{figure*}[t]
\centering
\includegraphics[width=\textwidth]{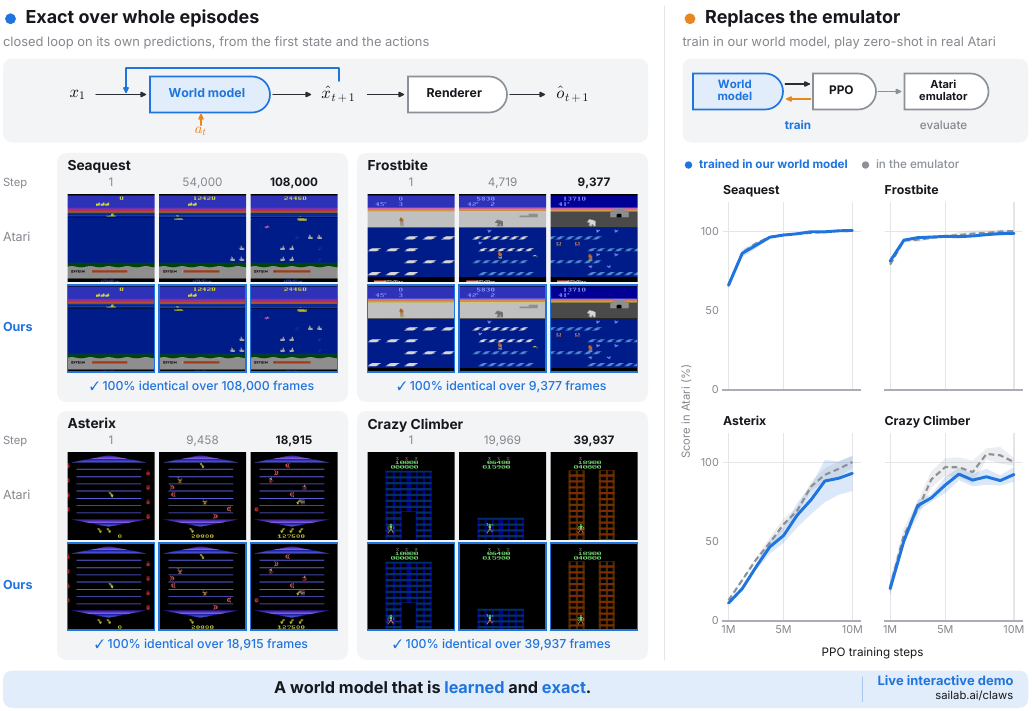}
\caption{\textbf{A world model that is learned and exact.}
\textbf{(a,~left)}~Starting from the first state $x_1$ and given only the actions $a_t$, our world model predicts each
next state $\hat{x}_{t+1}$ from its own previous prediction, and a renderer draws it as the frame $\hat{o}_{t+1}$.
Upper rows: the Atari emulator; lower rows: our world model at the same step across uncapped complete episodes (up to 108,000 frames in \game{Seaquest}).
\textbf{(b,~right)}~PPO agents trained inside our world model, from its rendered frames, and played zero-shot in the
real game learn as agents trained in the emulator do. Scores are relative to the emulator-trained agent's final score.}
\label{fig:teaser}
\end{figure*}

World models today come in two kinds.
Learned world models are trained from data and produce convincing futures~\cite{ha2018worldmodels,hafner2025dreamerv3,alonso2024diamond,valevski2024gamengen,bruce2024genie}, but they are approximations: errors accumulate, and after a few hundred steps the rollout is no longer the game.
Exact world models do exist, but their exactness is written, not learned: a program is compiled into network weights~\cite{lindner2023tracr,giannou2023looped}, or a language model writes the environment's rules as code~\cite{tang2024worldcoder,dainese2024cwm}.
So far, exact has meant written, and learned has meant approximate.
\textbf{We present \emph{Cloning Atari Worlds} (Claws), world models that are learned and exact.}

We study Atari 2600 games~\cite{bellemare2013ale}: complete interactive programs with diverse rules, hidden timers, and long-horizon dependencies, in which every step of a learned model can be checked against the emulator.
For each of 26 games, a Transformer is trained on recorded transitions of the game's internal state to advance that state one frame at a time, and a separate renderer draws each state as the screen.
The model is given no game code and no rules, only transitions.
Once started, it runs on its own predictions under the player's actions, with no correction from the emulator.

\textbf{The learned worlds run entire games without a single wrong state.}
Under four families of external agents that contributed no training data, 16,151 of 17,290 complete episodes (93.4\%) are exact from the first frame to the last, over thousands of frames and up to 20,000 (\cref{fig:teaser}a, \cref{tab:main}).
Whole-episode exactness is a demand on every single step: a model that is right in 99.9\% of steps would finish an episode of median length with probability below 0.2\%.
Under these external agents, ours predicts the next state without a wrong byte in 99.999\% of 119 million frames.
The learned worlds also stand in for the emulator: agents trained entirely inside them, where every reward the model gets wrong is an exploit waiting to be found, score as well in the real games as agents trained in the emulator (\cref{fig:teaser}b).

What makes this possible is that the state is digital (\cref{sec:method}).
In a continuous model, every step is slightly wrong and the errors add up; here, a step is either exactly right or wrong at one identifiable transition.
Three designs turn accumulating drift into identifiable transition failures.
\emph{Memory}: the state, together with the inputs of the step, holds everything that determines the next state.
\emph{Digital regeneration}: every step re-commits the state to discrete values, so step 10,000 does not inherit numerical residue from the 9,999 steps before it; whether a step fails depends on the interaction it meets, not on how long the world has run.
\emph{Transition coverage}: training must therefore cover the interactions that execution will meet; single-step supervision suffices.

Because a failure is a single transition, each one can be located and examined, and what we find is that \textbf{errors follow the data, and data teaches the rule}.
First errors concentrate on interactions the training data did not contain: a prediction on a combination of causes new to training is about 400 times more likely to fail than one on a covered combination.
In \game{Q*bert}, adding 4.4\% data that covers one interaction takes the model from 396 to 0 wrong on 406 held-out instances whose value pairs it never saw, while the same amount of other data leaves all 406 wrong: the data creates a dependency the network did not have.

In summary: (i)~learned world models that replace the simulator in 26 Atari games; (ii)~the mechanism, a digital state that turns drift into identifiable transition failures, with matched controls for memory and regeneration; and (iii)~evidence that first errors concentrate on uncovered interactions and that targeted data teaches a missing rule.
Learning from data and exact simulation are compatible: what separates a learned world model from a simulator is not a limit of learning, but what its state holds and what its data covers.
Live browser-playable Claws models running side by side with the Atari emulator are available at \url{https://sailab.ai/claws}.

\section{Related Work}
\label{sec:related}

\noindent\textbf{Learned world models.}
Neural networks have imitated games from pixels since early action-conditional video prediction in Atari~\cite{oh2015action} and World Models~\cite{ha2018worldmodels}. GameGAN~\cite{kim2020gamegan}, GameNGen~\cite{valevski2024gamengen}, DIAMOND~\cite{alonso2024diamond}, and the Genie models~\cite{bruce2024genie,genie3} made learned environments playable in real time, and model-based reinforcement learning trains agents inside learned worlds~\cite{kaiser2020simple,micheli2023iris,hafner2025dreamerv3}; learned simulators are now also used to evaluate robot policies~\cite{yang2024unisim,quevedo2025worldgym,guo2025ctrlworld} and to stand in for physical simulators during policy training and design optimization~\cite{hao2025mosim,tran2026alpharf}. Compounding rollout error is their classic bottleneck: it limits imagination to short horizons or calls for ensembles~\cite{janner2019mbpo,kurutach2018metrpo}, error-tolerant rollout training~\cite{chen2024diffusionforcing,huang2025selfforcing}, or direct non-recursive long-horizon prediction~\cite{li2026beyondmyopic}. High accuracy on recorded sequences does not make a true world model~\cite{vafa2024evaluating,kang2024far,li2025smallworlds}, even strong model-based agents in Atari rely on world models whose closed-loop rollouts rapidly break down~\cite{lu2026weakwm}, and interactive generative models remain far from faithful simulators~\cite{actbench,yang2026worldexam,wang2026generation}. We take the step from playable to exact: the learned world is checked against the emulator at every frame of complete episodes, and it is trained with single-step supervision alone.

\noindent\textbf{Written world models.}
Exactness has been obtained by writing the world instead of learning it. Programs can be compiled into Transformer weights~\cite{weiss2021rasp,lindner2023tracr,giannou2023looped}, so that the network executes an algorithm by construction. Code world models have a language model write the environment's transition and reward functions as a program, refined against observed trajectories~\cite{tang2024worldcoder,dainese2024cwm}; their exactness is that of the program, and they rely on the language model's prior knowledge and on states it can read as symbols with meaning. In both cases the rules are supplied as code; our models receive transitions only, and the rules enter through gradient descent (\cref{sec:coverage-findings}). The closest precedent for learned exactness is the Neural Game Engine~\cite{bamford2020nge}, which learns small deterministic grid games exactly from pixels with a network built around local grid rules; we show exactness in complete console games, over episodes of up to 20,000 frames and under agents outside the training data.

\noindent\textbf{State, coverage, and verifiable simulation.}
Recent work pursues long-horizon consistency through retrieved or recurrent memory~\cite{xiao2025worldmem,po2025ssm} and by regularizing the geometry of continuous latent states for deterministic world cloning~\cite{xia2026cloning}, while Hansen and Wang~\cite{hansen2026hallucination} link hallucinations in pixel world models to low data coverage. Complementary work uses counterfactual state interventions to probe whether RL value functions implicitly encode environment rules~\cite{naderi2026visualizing}; here we build explicit executable world models whose rollouts are exact until their first error, so every failure is located at one transition, its causes are identified by intervening on the emulator, and matched controls show that covering the interaction creates the rule. Learned physical simulators~\cite{sanchez2020gns,hao2025mosim} and prior models of Atari RAM transitions~\cite{velickovic2022rmr} learn dynamics over an explicit state; we show that such a model runs complete episodes in closed loop without a single error and replaces the simulator for training agents.

\section{From Drift to Identifiable Failures}
\label{sec:method}

\begin{figure*}[t]
\centering
\includegraphics[width=\textwidth]{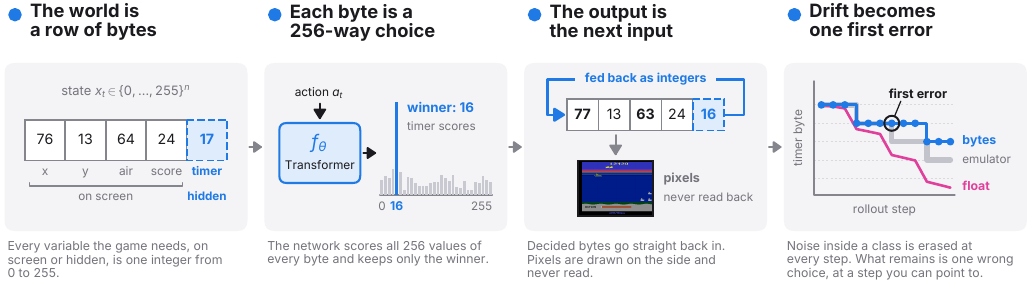}
\caption{\textbf{A learned world that runs on a digital state.}
From left to right.
\textbf{State:} the world is a row of bytes $x_t \in \{0,\ldots,255\}^n$ that holds every quantity determining the next step, whether on screen ($x$, $y$, $\text{air}$, $\text{score}$) or hidden ($\text{timer}$) (\cref{sec:memory}).
\textbf{Choice:} from the state and the player's action $a_t$, the dynamics Transformer $f_\theta$ scores all 256 values of every byte and keeps only the most likely one (\cref{sec:regeneration}).
\textbf{Feedback:} the chosen integers are the next input; pixels are drawn from them as a side output that never returns to $f_\theta$ (\cref{sec:render}).
\textbf{First error:} a continuous state (float) drifts away from the emulator from the first step, whereas the byte state equals the emulator until one wrong choice, the first error, which is then carried forward as faithfully as a right one.
Byte values, scores, and trajectories are illustrative.}
\label{fig:method}
\end{figure*}

A neural network computes approximately; if its output is fed back as its next input, the deviations compound into drift with no first error to point to.
We organize a learned world so that this cannot happen (\cref{fig:method}).
The network's weights store the world's invariant rules; an explicit state $x_t$ stores what has happened in one particular run.
At each step, a dynamics network $f_\theta$ maps the state, the player's action $a_t$ and, where the game takes one, a runtime input $u_t$ to the next state $x_{t+1}$, which is committed to discrete values and fed straight back; a memoryless renderer $g_\phi$ draws the state as pixels.
Three designs make every step either exactly right or wrong at one identifiable transition: \emph{memory} makes the next state a function of what the model holds (\cref{sec:memory}); \emph{digital regeneration} makes every step start from an exact state (\cref{sec:regeneration}); whether a step fails then depends only on the interaction it meets, a matter of \emph{transition coverage} (\cref{sec:coverage}).

\subsection{Memory}
\label{sec:memory}

\noindent\textbf{The state holds everything that determines the next step.}
A timer can keep counting after it leaves the screen; a hidden mode can decide how an identical-looking scene responds to the next action.
Two visual histories that look the same can therefore lead to different futures, which no predictor reading a window of past frames can tell apart.
We therefore give the model a persistent state instead of a context of frames.
In Atari, we ground $x_t$ in the game's internal memory, which holds what the screen hides and lets us check every transition against the emulator.
An audit against the emulator removes the bytes that do not affect the future (\cref{app:protocol}), leaving a compact state $x_t\in\{0,\ldots,255\}^n$ with $n$ between 18 and 118.
Where a game's step also reads values produced during the frame, they enter as runtime inputs $u_t$ of the transition (\cref{app:protocol}).
Once execution starts, the model advances its own predicted state $\hat{x}_t$ from $a_t$ and $u_t$ alone, with no access to earlier frames or to emulator states.

\subsection{Digital Regeneration}
\label{sec:regeneration}

\noindent\textbf{Every step re-commits the state to discrete values.}
The model predicts each next-state byte as a distribution over its 256 values and commits to the most likely one; only that integer is fed back:
\begin{equation}
\hat{x}_{t+1,i}=\underset{v\in\{0,\ldots,255\}}{\operatorname{arg\,max}}\;
 f_\theta(\hat{x}_t,a_t,u_t)_{i,v},
\qquad \hat{x}_{t_0}=x_{t_0}.
\label{eq:digital_rollout}
\end{equation}
This is signal regeneration as in digital communication and logic~\cite{oliver1948philosophy_pcm,vonneumann1956}: a repeater decides which symbol was sent and re-emits it clean instead of passing on analog distortion.
A perturbation inside the network that does not cross a byte's decision boundary leaves no trace in the next state (\cref{sec:discrete-findings}).

\noindent\textbf{Step 10,000 does not inherit numerical residue from the 9,999 steps before it.}
Until its first error, a rollout's state equals the emulator's ($\hat{x}_t = x_t$), so every step starts from an exact state and time by itself brings no drift; a late step is harder than an early one only if it meets an interaction the model has learned less well.
Regeneration erases drift, not wrong decisions: a wrongly chosen byte is carried forward as faithfully as a right one, which is what makes the first error a well-defined event.

\noindent\textbf{Architecture.}
We implement $f_\theta$ as a Transformer~\cite{vaswani2017attention,kimi2026attnres} with one token per state byte (\cref{app:training}).
Each token sums a shared embedding of the byte's current value ($0$--$255$) and a learned embedding of its identity, plus embeddings of $a_t$ and $u_t$, and a shared 256-way head predicts every byte's next value.

\subsection{Transition Coverage}
\label{sec:coverage}

\noindent\textbf{Single-step supervision suffices; what remains is to cover the interactions.}
Multi-step rollout training, direct long-horizon objectives~\cite{li2026beyondmyopic}, scheduled sampling, or noise injection are unnecessary: with memory and regeneration in place, every step of a rollout before its first error is a single-step prediction from an exact state.
We therefore train $f_\theta$ with single-step teacher-forced cross-entropy on emulator transitions alone:
\begin{equation}
\mathcal{L}(\theta) = -\sum_{i=1}^{n} \log p_\theta\!\left(x_{t+1,i} \mid x_t, a_t, u_t\right).
\label{eq:state_loss}
\end{equation}
What it cannot supply is the interactions themselves: in natural play, a rare interaction---crossing a score threshold, losing the last life, colliding at an unusual angle---may occur a handful of times in millions of frames.
Learning an executable world is therefore a problem of transition coverage, not of rollout horizon.

\noindent\textbf{Deep states, mixed players, and every action at key states.}
A strong player carries play deep into each game, with erratic actions mixed into late-game states; using model uncertainty to identify where predictions are unreliable~\cite{hao2026calibration}, a teacher model then selects \emph{key states} where its predictions are uncertain or rarely changing bytes change, and at these states only the emulator executes every legal action for one step.
The model thus sees how the world responds to every action where the response is hardest to learn; the full procedure is in \cref{app:training}.

\subsection{Rendering}
\label{sec:render}

A memoryless renderer $g_\phi$ maps the predicted state $x_t$ to the native $210\times 160$ frame by classifying every pixel among Atari's 128 colors (\cref{app:render}).
Its output never returns to $f_\theta$, so a wrong pixel stays on the screen and cannot corrupt the state.
Reward and termination are read from the predicted state, as the Arcade Learning Environment~\cite{bellemare2013ale} reads them from the console's memory.

\section{Replacing the Simulator}
\label{sec:running}

\subsection{Three Tests of a Simulator}
\label{sec:protocol}

We call a learned world \emph{simulator-grade} when it can stand in for the simulator: under any sequence of actions it produces the same rollouts, so agents can be trained in it as they are trained in the simulator.
We test this with three questions of increasing strictness.
Does it run whole episodes without a wrong state (\cref{sec:long})?
Does it still do so under agents it never saw in training (\cref{sec:beyond})?
And does it hold when an optimizer searches it for errors, as an agent trained inside it does (\cref{sec:simuse})?

\noindent\textbf{Exactness.}
The emulator supplies the ground truth at every frame.
A transition is \emph{state-exact} when every predicted byte matches, a frame is \emph{pixel-exact} when all $210\times160$ pixels match, and an episode is \emph{whole-episode exact} when every state matches from the first frame to the last; one wrong byte in one frame fails the episode.

\noindent\textbf{Players.}
Each game is evaluated on 256 held-out episodes of its training players (\emph{Same-Policy}) and on the complete episodes of four external agent families that differ in architecture, training algorithm, and skill: the published agents of DIAMOND~\cite{alonso2024diamond} and IRIS~\cite{micheli2023iris}, DQN from Atari Agents~\cite{gogianu2022agents}, and PPO from CleanRL~\cite{huang2022cleanrl} (665 episodes per game; \cref{app:protocol}). Three further families on 16 games are reported in \cref{app:families}. None of these agents contributed training data. Every episode runs to game over or to a 20,000-frame horizon.

\begin{table*}[t]
\centering
\footnotesize
\setlength{\tabcolsep}{5.5pt}
\renewcommand{\arraystretch}{0.96}
\begin{tabular}{@{}lrrrrrrrc@{}}
\toprule
 & \multicolumn{2}{c}{Same-Policy (\% exact)} & \multicolumn{5}{c}{External agents (\% exact)} & \multicolumn{1}{c}{Agent training} \\
\cmidrule(lr){2-3}\cmidrule(lr){4-8}\cmidrule(lr){9-9}
Game & \multicolumn{1}{c}{Step} & \multicolumn{1}{c}{Episode} & \multicolumn{1}{c}{DIAMOND} & \multicolumn{1}{c}{IRIS} & \multicolumn{1}{c}{DQN} & \multicolumn{1}{c}{PPO} & \multicolumn{1}{c}{All} & \multicolumn{1}{c}{Train ratio [95\% CI]} \\
\midrule
Alien & 99.9994 & 92.2 & 99.6 & 100.0 & 98.0 & 99.0 & 99.5 & 0.85 [0.68, 0.98] \\
Amidar & 99.9998 & 96.5 & 78.9 & 84.8 & 98.0 & 94.1 & 85.0 & 1.14 [0.74, 1.85] \\
Assault & 99.9997 & 96.5 & 99.6 & 98.0 & 98.0 & 92.2 & 97.7 & 0.72 [0.46, 1.19] \\
Asterix & 100 & 100.0 & 98.8 & 98.8 & 96.1 & 98.0 & 98.5 & 1.09 [0.81, 1.37] \\
Bank Heist & 99.9996 & 98.8 & 99.2 & 96.1 & 74.5 & 99.0 & 96.1 & 1.02 [0.85, 1.22] \\
Battle Zone & 99.9984 & 73.8 & 96.9 & 91.0 & 86.3 & 83.3 & 91.7 & 0.89 [0.79, 0.99] \\
Boxing & 99.9998 & 98.8 & 82.0 & 92.6 & 100.0 & 96.1 & 89.6 & 1.00 [1.00, 1.01] \\
Breakout & 100 & 100.0 & 100.0 & 100.0 & 98.0 & 100.0 & 99.8 & 1.12 [0.96, 1.33] \\
Chopper Command & 99.9995 & 92.2 & 91.4 & 76.6 & 84.3 & 92.2 & 85.3 & 0.93 [0.72, 1.28] \\
Crazy Climber & 99.9994 & 93.0 & 91.4 & 88.7 & 78.4 & 73.5 & 86.6 & 1.03 [0.95, 1.14] \\
Demon Attack & 99.9997 & 96.1 & 98.8 & 97.7 & 94.1 & 95.1 & 97.4 & 0.75 [0.53, 1.03] \\
Freeway & 100 & 100.0 & 100.0 & 100.0 & 100.0 & 100.0 & 100.0 & 1.04 [0.91, 1.19] \\
Frostbite & 99.9968 & 94.9 & 100.0 & 100.0 & 94.1 & 76.5 & 95.9 & 1.08 [1.02, 1.16] \\
Gopher & 99.9999 & 99.6 & 96.1 & 98.0 & 96.1 & 98.0 & 97.1 & 0.66 [0.40, 1.09] \\
H.E.R.O. & 99.9999 & 98.8 & 96.9 & 88.3 & 94.1 & 99.0 & 93.7 & 1.09 [0.98, 1.22] \\
James Bond & 99.9962 & 64.1 & 93.8 & 87.1 & 88.2 & 9.8 & 77.9 & 0.90 [0.75, 1.04] \\
Kangaroo & 99.9999 & 99.2 & 13.3 & 100.0 & 15.7 & 66.7 & 55.0 & 1.26 [0.97, 1.71] \\
Krull & 99.9994 & 96.5 & 96.1 & 99.6 & 94.1 & 95.1 & 97.1 & 1.01 [0.88, 1.16] \\
Kung-Fu Master & 99.9997 & 98.0 & 97.7 & 97.3 & 98.0 & 92.2 & 96.7 & 1.07 [0.97, 1.16] \\
Ms.\ Pac-Man & 99.9998 & 97.7 & 99.6 & 100.0 & 96.1 & 97.1 & 99.1 & 0.97 [0.78, 1.23] \\
Pong & 100 & 100.0 & 100.0 & 99.2 & 98.0 & 100.0 & 99.5 & 1.00 [1.00, 1.00] \\
Private Eye & 99.9995 & 94.9 & 97.7 & 100.0 & 94.1 & 73.5 & 94.6 & -- \\
Q*bert & 99.9998 & 98.8 & 100.0 & 100.0 & 92.2 & 100.0 & 99.4 & 0.95 [0.82, 1.07] \\
Road Runner & 99.9993 & 93.0 & 98.4 & 98.0 & 100.0 & 98.0 & 98.3 & 1.10 [0.00, 2.84] \\
Seaquest & 99.9999 & 98.8 & 99.6 & 99.6 & 96.1 & 94.1 & 98.5 & 1.02 [0.99, 1.04] \\
Up'n Down & 99.9993 & 90.6 & 99.6 & 98.8 & 96.1 & 95.1 & 98.3 & 0.99 [0.95, 1.04] \\
\midrule
All 26 games & 99.9994 & 94.7 & 93.3 & 95.8 & 90.7 & 89.1 & 93.4 & 1.01 [0.97, 1.03] \\
\bottomrule
\end{tabular}
\caption{\textbf{State exactness and agent training across 26 Atari games.} \emph{Same-Policy}: single-step (\emph{Step}; 100 denotes no error) and whole-episode (\emph{Episode}) state exactness on held-out episodes of the training players. \emph{External agents}: whole-episode state exactness under four agent families that contributed no training data. \emph{Agent training}: emulator score of PPO trained only in the learned world, relative to PPO trained in the emulator (95\% CI). \game{Private Eye} is omitted from agent training because neither arm learns.}
\label{tab:main}
\end{table*}

\subsection{Whole Episodes Without a Wrong State}
\label{sec:long}

\noindent\textbf{Whole episodes run without a single wrong byte.}
In closed loop, 6,305 of 6,656 same-policy episodes are exact from the first frame to the last (94.7\%); four games are exact in all 256 episodes and 13 in at least 250 (\cref{tab:main}).
These episodes average more than 12,000 frames over states of 18--118 bytes: up to 2.4 million consecutive byte decisions per episode, each made from the model's own previous output.
\game{Freeway} runs all 256 same-policy and all 665 external episodes without a single error.

\noindent\textbf{This requires single steps that are exact to a few parts per million.}
On the same held-out episodes, only 466 of 82,422,997 predicted transitions contain a wrong byte (99.9994\%); every game exceeds 99.996\%, and \game{Asterix}, \game{Breakout}, \game{Freeway}, and \game{Pong} make no single-step error at all (\cref{tab:stepacc}).
Since a rollout is exact until its first error, this is also the per-frame rate at which closed-loop execution fails.

\noindent\textbf{The renderer reproduces whole episodes pixel for pixel.}
With the renderer in the loop, the learned world becomes an action-to-pixel simulator.
Started from the first frame and driven only by a test agent's actions, it reproduces long games of \game{Seaquest}, \game{Frostbite}, \game{Asterix}, and \game{Crazy Climber} with every state exact, and every frame shown in \cref{fig:teaser}a is pixel-identical to the emulator's.
In \game{Freeway}, all 256 held-out episodes of 8,191 frames are state-exact and 235 match in every pixel of every frame; all 29 wrong frames among 2.1 million lie on state-exact frames, so display errors stay on the screen and never enter the dynamics.

\begin{figure*}[t]
\centering
\includegraphics[width=\textwidth]{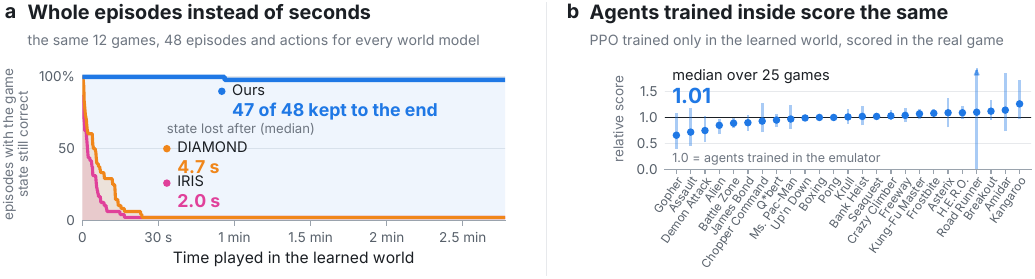}
\caption{\textbf{The learned worlds stay exact over whole episodes and train agents for the real game.}
\textbf{(a)}~Share of episodes whose game state is still correct, against time played, for our world model and the published DIAMOND and IRIS world models, on the same 48 episodes of DIAMOND's agent in 12 games (\cref{app:diamond}).
\textbf{(b)}~Score in the real game of PPO agents trained only inside the learned world, relative to PPO agents trained in the emulator (95\% CI), for the 25 games of \cref{tab:main}.}
\label{fig:running}
\end{figure*}

\noindent\textbf{Pixel world models lose the game state within seconds.}
On the same 48 episodes of DIAMOND's agent in 12 games, the published DIAMOND~\cite{alonso2024diamond} and IRIS~\cite{micheli2023iris} world models lose the game state, read from their frames by a probe, after a median of 4.7 and 2.0 seconds, and each keeps it to the end in one episode---consistent with closed-loop diagnostics of pixel world-model agents in Atari~\cite{lu2026weakwm}---whereas ours keeps it in 47 (\cref{fig:running}a, \cref{app:diamond}).

\subsection{Under Agents Never Seen in Training}
\label{sec:beyond}

\noindent\textbf{Exactness does not depend on who plays.}
A model could reach high accuracy on its training players by fitting their habits rather than the game.
Under the four external agent families, 16,151 of 17,290 complete episodes are exact (93.4\%): 95.8\% under \game{IRIS}, 93.3\% under \game{DIAMOND}, 90.7\% under \game{DQN}, and 89.1\% under \game{PPO} (\cref{tab:main}).
These episodes last up to 20,000 frames (median 6,442 under \game{IRIS}, \game{DQN}, and \game{PPO}).
Frame by frame, the rollouts under these external agents make 1,139 first errors in 119 million next-state predictions: 99.999\% of them are exact.
Seventeen of the 26 games exceed 95\% whole-episode exactness, and families as different as \game{IRIS} and \game{PPO} differ by less than seven points.

\noindent\textbf{The learned worlds stay exact on interactions rare in training.}
External agents lead the game into states the training players never produced.
On transitions whose combination of causes appeared fewer than ten times in training (\cref{sec:coverage-findings}), 99.99\% of predictions are still exact.

\subsection{Under an Optimizer: Agent Training}
\label{sec:simuse}

\noindent\textbf{An optimizer is the strictest player.}
Recorded agents test a learned world where they happen to go.
A learning agent goes where the return is highest, and a world model that pays a reward the real game would not pay is, to such an optimizer, the best place to go.
If agents trained inside the learned world score in the emulator as agents trained in the emulator do, the optimizer found no such place.

\noindent\textbf{Agents trained in the learned world transfer to the real game.}
We train PPO agents~\cite{schulman2017ppo} for 10 million steps entirely inside the learned world and then play them zero-shot in the emulator.
Relative to PPO trained in the emulator, they reach a median score ratio of 1.01 (95\% CI $[0.97, 1.03]$ over 25 games; \cref{tab:main}, \cref{fig:running}b); the ratio is at least 0.90 in 20 of the 25 games.
Ten million steps of optimization against the learned world produce agents that the real game scores the same.
The learned world also stays exact under the agents it trains, and its rewards agree with the emulator's; these checks are reported in \cref{app:families}.

\noindent\textbf{Training from pixels works as well.}
PPO agents that see only the renderer's frames learn in the learned world as fast as agents in the emulator and reach 92--100\% of their score at 10 million steps in \game{Seaquest}, \game{Frostbite}, \game{Asterix}, and \game{Crazy Climber} (\cref{fig:teaser}b).

\subsection{Where Episodes Fail}
\label{sec:limits}

About one external episode in fifteen still contains a wrong state, and the failures are not spread evenly: in \game{Kangaroo}, exactness falls to 13.3\% under \game{DIAMOND} agents, which score beyond anything reached in training.
To understand such failures, we first ask why the learned worlds stay exact for so long (\cref{sec:why}), and then where a first error falls and what removes it (\cref{sec:world}).

\section{Ablating Memory and Regeneration}
\label{sec:why}

This section tests the first two designs against their alternatives: a window of frames instead of a state (\cref{sec:mem-findings}), and a continuous state instead of a digital one (\cref{sec:discrete-findings}).

\begin{figure*}[t]
\centering
\includegraphics[width=\textwidth]{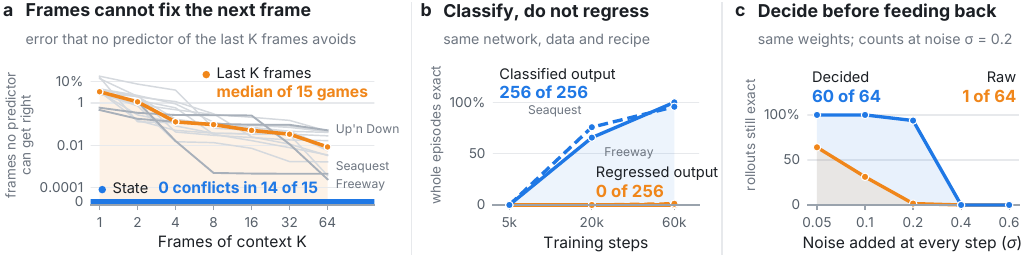}
\caption{\textbf{A context of frames cannot determine the next step; a regenerated state does not drift.}
\textbf{(a)}~Minimum error of \emph{any} predictor that sees the last $K$ frames and the action (15 games, grey; median, orange), against the state, whose successor is unique in 14 of the 15 games (blue).
\textbf{(b)}~Whole episodes exact over training, for a network that classifies each byte (blue) and one that regresses a continuous code (orange), both with the decided value fed back.
\textbf{(c)}~One \game{Freeway} network under noise of size $\sigma$ at every step: rollouts that stay exact with the decided value (blue) or the raw output (orange) fed back.}
\label{fig:ablation}
\end{figure*}

\subsection{Memory Versus a Context of Frames}
\label{sec:mem-findings}

\noindent\textbf{Recent frames do not determine the next frame.}
Across 333 million frames of natural play from 15 games, we group all moments that share the same last $K$ rendered frames and action, and count how often they are followed by different next frames.
The fraction outside the majority outcome is the minimum error that \emph{any} deterministic predictor from $K$ frames must make, whatever its architecture and however it is trained.
With $K=1$, this irreducible error is 0.5--18.5\% per frame.
It falls as $K$ grows but reaches zero in no game (\cref{fig:ablation}a): with $K=64$ frames, more than a second of play, it remains between $2.5\times10^{-6}$ (\game{Freeway}) and $5\times10^{-4}$ (\game{Up'n Down}).
In \game{Seaquest} it stops falling at $K=8$: what remains is memory that never appears on screen, however long the window.
Over $10^4$ frames, even such small per-frame ambiguity is fatal to whole-episode exactness.
A world model that predicts from a context of recent frames therefore cannot be exact, however capable its network (see also \cref{app:context}).

\noindent\textbf{A few dozen bytes determine it.}
The same test applied to the model's inputs---state bytes, action, and runtime input---finds zero conflicting successors in 14 of the 15 games, and 285 in 22.7 million frames of \game{Assault}.
Memory is a property of the information a model carries forward, not of the network that reads it.

\noindent\textbf{When a determining input is missing, exactness breaks.}
Across all first errors, a cause missing from the inputs is the second most common source (37\%; \cref{sec:coverage-findings}); the seven games in which supplying non-RAM hardware signals removes full-state conflicts are detailed in \cref{app:protocol}.

\subsection{Digital Versus Continuous State}
\label{sec:discrete-findings}

A digital state does two things: its discrete output makes single steps exact, and its discrete feedback keeps their errors from accumulating.
We test each against a continuous counterpart.
We train the same network on the same data with the same recipe, but with frozen random value codes and an output head that emits a vector in code space, trained either to regress the next code (\emph{analog}) or to classify among the codes (\emph{digital}; \cref{app:regression}).

\noindent\textbf{Trained identically, a network with continuous output cannot finish an episode.}
With the decided value fed back in both networks, the digital network runs all 256 same-policy \game{Freeway} episodes exactly after 60k steps and the analog network none; in \game{Seaquest}, 245 of 256 against 3 (\cref{fig:ablation}b).
The analog network is wrong in only 259 of 2.1 million \game{Freeway} steps, but that is one step per episode: regression onto a continuous code does not reach the few parts per million that whole episodes need.

\noindent\textbf{With the weights fixed, continuous feedback drifts and decided feedback does not.}
To isolate the feedback, we hold the weights fixed and compare feeding back the decided code with feeding back the raw output, inside the longest stretch of each episode in which every single step is predicted correctly.
Fed back raw, the analog network's output derails all 671 \game{Freeway} stretches after 5k training steps, 7 after 20k and none after 60k (\game{Seaquest}: \cref{app:regression}).
A continuous state stays on track only as far as the network has learned to land on the symbols, and noise exposes the difference: at $\sigma=0.1$ (\cref{fig:ablation}c), the 20k \game{Freeway} network stays exact in 20 of 64 stretches with raw feedback and in all 64 with decided feedback.

\noindent\textbf{Perturbations below the decision margin are erased in a single step.}
We add Gaussian noise to every fed-back byte embedding at every step of a closed-loop rollout in the main models.
A single step attenuates a perturbation that flips no decision by a median factor of $3\times10^{-9}$, and survival under noise is predicted by the single-step flip rate alone ($r=0.96$ across games and noise levels): a rollout fails at its first flipped decision, and nothing builds up between flips.
The noise protocol, the per-model results, and how closely the networks land on the symbols are in \cref{app:noise}.

With memory held in the state and drift erased at every step, every remaining error is a single wrong decision made from an exact state.
Which decisions go wrong?

\section{Data Teaches the Rule}
\label{sec:world}

A learned world should be wrong where its data did not teach a rule, and supplying the data should supply the rule; because every failing rollout has one first wrong transition, both statements can be tested.

\begin{figure*}[t]
\centering
\includegraphics[width=\textwidth]{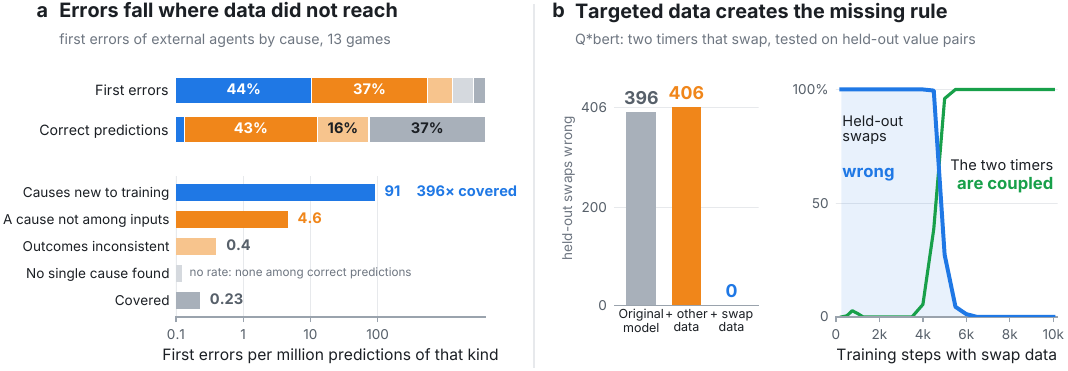}
\caption{\textbf{First errors concentrate on uncovered interactions, and targeted data creates the missing rule.}
\textbf{(a)}~First errors of 949 failing episodes in a diagnostic set of 13 games, by the cause of the wrong transition, against correct predictions (top), and the rate at which a prediction of each kind is a first error (bottom): a combination of causes new to training fails about $400\times$ more often than a covered one.
\textbf{(b)}~\game{Q*bert}. Left: held-out timer swaps predicted wrong by the original model, by a model trained with 4.4\% additional ordinary data, and by a model trained with 4.4\% data covering the swap. Right: during training with the swap data, the errors vanish as the dependency between the two timers forms in the network (share of interventions on one timer that change the prediction of the other as the rule requires).}
\label{fig:dissect}
\end{figure*}

\subsection{Where First Errors Fall}
\label{sec:coverage-findings}

\noindent\textbf{Every first error can be traced to its causes.}
We classify failures by their true cause on a diagnostic set: 13 games and all 4,920 episodes of Sample Factory~\cite{petrenko2020sf} and DIAMOND agents, 949 of which fail.
At each first error, we query the emulator to find which state bytes and actions actually affect the wrong byte's next value, perturbing one input at a time; these are the transition's \emph{causes}.
We then search the model's 54--80 million training transitions for that exact combination of cause values and check whether it always produced the same outcome (\cref{fig:dissect}a; the full breakdown is in \cref{tab:census}, \cref{app:census}).

\noindent\textbf{First errors concentrate on combinations the data did not contain.}
In 44\% of first errors the combination of causes is new to training, most often never seen at all, although such combinations make up only 3\% of correct predictions.
Covered predictions---whose causes were seen at least ten times, are all among the model's inputs, and always led to the same outcome---make up 37\% of correct predictions but only 4\% of first errors.
A prediction on a new combination is about $400\times$ more likely to fail than a covered one.
In a further 37\% of first errors, at least one cause is missing from the model's inputs, the failure that memory is meant to prevent (\cref{sec:mem-findings}).
Because single-byte perturbation misses triggers that need several bytes at once, 44\% is a lower bound.
For the models of \cref{tab:main} under \game{IRIS}, \game{DQN}, and \game{PPO} agents, the same census finds 76\% of 645 first errors on new combinations (\cref{app:prospective}).

\subsection{Targeted Data Creates a Missing Rule}
\label{sec:teach}

\noindent\textbf{A rule the model does not have.}
\game{Q*bert} keeps two timers in two bytes.
Normally one counts down by one per frame and the other does not change; over 2.6 million such steps the model makes two errors.
After certain events the two bytes instead exchange their contents every frame, one of them decremented: each timer's next value is computed from the \emph{other} timer.
This swap occurs in only 746 of the 5 million training transitions, with a few hundred of the tens of thousands of possible value pairs, and the model fails on 396 of 406 held-out swaps.

\noindent\textbf{Two models that differ only in what 4.4\% of their data covers.}
We train two models from the same initialization, on the same data in the same order, each with 4.4\% additional emulator-labeled transitions.
For the \emph{targeted} model, the additions are the swap states of the training data with the two timers set to random values; every value pair that occurs in the test set is excluded.
For the \emph{control} model, they are the same number of ordinary states with a timer set to a random value: the same kind of perturbation and the same amount of data, without the swap.

\noindent\textbf{The targeted model executes the rule on value pairs it never saw.}
The targeted model makes no error on the 406 held-out swaps; the control fails on all 406 (\cref{fig:dissect}b).
The gain comes neither from more data nor from perturbed states as such, and none of the test pairs was among the added examples.

\noindent\textbf{The dependency did not exist in the network, and the data created it.}
The swap requires each timer's prediction to read the other timer.
Following counterfactual state-intervention diagnostics for probing learned environment rules~\cite{naderi2026visualizing}, we test this directly by an interchange intervention: on swap steps, we replace one timer's input value with random values and ask whether the prediction of the other timer changes as the rule requires.
In the original and the control model it almost never does (at most 0.4\% of interventions): no path connects the two bytes.
In the targeted model it does in more than 99\% of interventions, in both directions.
Over training, all 406 swaps stay wrong for the first 4,000 steps; the dependency forms between steps 4,000 and 5,500, and from step 6,500 no swap is wrong (\cref{fig:dissect}b, right; \cref{app:coverage}).
The rule was missing from the network because it was missing from the data, and covering it in the data put it in the network.

\subsection{Extending Coverage in Whole Games}
\label{sec:improve}

\noindent\textbf{Coverage means the whole situation, not one value pair.}
In \game{Kangaroo}, external agents trigger a bottom-floor event the training players never caused.
Adding real states from half of the failing episodes fixes every error on the held-out half (107 $\to$ 0 wrong of 118), whereas synthesizing only the missing byte-value pair inside otherwise unrelated states does not (106 of 118 wrong).
\Cref{tab:repair} in \cref{app:census} lists the three repairs with their matched controls.

\noindent\textbf{A different player covers a different part of the world.}
In \game{Bank Heist}, RL agents reach cities 20--21 while the planner that produced the training data stops at city 17, and the model trained on planner data alone is exact in none of the \game{DQN} and \game{PPO} episodes.
Replacing one-fifth of the training data with an RL agent's play raises whole-episode exactness under the external \textsc{IRIS}, \textsc{DQN}-family, and \textsc{PPO} agents from 24.1\% to 88.0\%.

Targeted data can teach a missing rule, extending where the learned world executes exactly.

\section{Discussion and Conclusion}
\label{sec:discussion}

\noindent\textbf{A world model meant as a simulator should be judged by running it.}
A model that will train agents, evaluate policies, or host interactive worlds should be run as a simulator is run: over whole episodes, under players outside its training data, and in the workloads a simulator serves.
This standard asks more than visual metrics do, and gives more back: every failure becomes a located transition whose rule can be taught.
Here we exercised the learned worlds with zeroth-order PPO; extending simulator-grade fidelity to differentiable dynamics also opens the door to first-order policy optimization through environment gradients~\cite{lu2026nablapo}.

\noindent\textbf{Memory and regeneration are design targets for worlds learned from pixels.}
Our models learn over the game's internal state; the first two designs say what a state discovered from pixels needs: it must determine its own future where recent frames do not, and it must be regenerated at every step so that numerical residue cannot accumulate.
Progress toward discovering such states from raw observations---whether by structuring continuous latent geometry for long-horizon cloning~\cite{xia2026cloning} or by learning lossless compressed latent states in rate-verifiable visual environments~\cite{chao2026bitlimit}---directly targets this bottleneck.
Both properties can be tested on any candidate latent state without access to ground-truth memory---the first by searching for identical inputs with different futures, the second by injecting noise into the fed-back state.
A state that holds the world's memory, regeneration at every step, and the audit of single transitions carry over to continuous physics, intrinsic stochasticity, and open-ended 3D worlds, where bit-exact verification is not available.

\noindent\textbf{Conclusion.}
A world model learned from data can be the simulator, not an approximation of it.
In 26 Atari games, a Transformer trained on recorded transitions executes whole episodes of up to 20,000 frames without a single wrong byte, under external agents and under agents trained inside it.
A digital state turns accumulating drift into identifiable transition failures, and targeted data can teach a missing rule, extending where the learned world executes exactly.

\section*{Acknowledgments}
We thank Ruby Compute System for computing infrastructure support.

\section*{LLM Usage Statement}
We used a large language model (Claude, by Anthropic) as an assistant during this project.
It assisted with writing and revising the manuscript, with implementing and debugging the code for experiments, analyses, and figures, and with keeping track of experiment runs and their records.
The method and the experiments were designed by the authors, who verified every reported number against the experiment records, reviewed the entire paper, and are responsible for its content.
No experimental data or results were generated by the model.

{
    \small
    \setlength{\bibsep}{0.5pt plus 0.5pt minus 0.5pt}
    \bibliographystyle{ieeenat_fullname}
    \bibliography{references}
}

\clearpage
\appendix
\section{State, Inputs, and Protocol}
\label{app:protocol}

\noindent\textbf{Empirically verified state closure.}
The Atari 2600 maintains 128 bytes of RAM alongside processor, I/O, and video-hardware (TIA) registers, many of which are unused or redundant in a given game.
For each game, we represent the persistent state as a subset of state bytes $x_t \in \{0,\ldots,255\}^n$, with $n$ between 18 (\game{Pong}) and 118 (\game{Q*bert}) (\cref{tab:protocol}), selected by an empirical closure audit against the emulator without inspecting the game's code.
Starting from all 128 RAM bytes (excluding PRNG-state bytes when random draws enter as runtime inputs), a byte is omitted only if omitting it preserves 100\% single-step exactness on training audit states, held-out validation states, and multi-step closed-loop recursive windows.
Display-only bytes needed for rendering (e.g., score digits or glyph pointers) are retained in $x_t$ and re-verified for closure.
In \game{Breakout} and \game{Pong}, the 4-byte paddle register is predicted inside $x_t$.

\noindent\textbf{Autonomous vs.\ conditional execution.}
Every model receives the player's action $a_t$ at each 60\,Hz frame (without frame skipping, sticky actions, or initial no-ops).
Execution falls into two regimes (\cref{tab:protocol}):
\begin{itemize}[leftmargin=*,nosep]
  \item \emph{Autonomous (action-only) execution (14 games):} $a_t$ is the only per-frame input, so rollouts and RL training require zero emulator steps. Across these 14 games, the learned worlds average 97.2\% whole-episode exactness on same-policy episodes and 92.5\% across all four external agent families.
  \item \emph{Conditional execution with runtime inputs $u_t$ (12 games):} Seven games (\game{Alien}, \game{Demon Attack}, \game{H.E.R.O.}, \game{Krull}, \game{Kung-Fu Master}, \game{Q*bert}, \game{Road Runner}) receive hardware collision or video-chip fields computed by the TIA chip outside the 128-byte RAM; without them, RAM alone is not closed under next-step transitions. Supplying these signals (identified across all 26 games by an automatic non-RAM bit-flip scan) removes full-state conflicts (7-game mean: 96.2\% same-policy, 97.4\% external). Five games (\game{Amidar}, \game{Assault}, \game{Battle Zone}, \game{James Bond}, \game{Ms.\ Pac-Man}) receive per-step random draws as $u_t$, conditioning the dynamics on each random outcome rather than predicting the PRNG (5-game mean: 85.7\% same-policy, 90.3\% external). During agent training in these 12 games (\cref{app:tables}), an emulator stepped with the same actions supplies $u_t$ while the agent observes only the learned world's predicted state.
\end{itemize}

Rollouts start at the first interactive frame (frame 0 in most games; e.g., frame 239 in \game{Gopher}, 338 in \game{Crazy Climber}, 361 in \game{Kung-Fu Master}); once neural execution begins, predicted bytes are fed back without emulator state correction.

\begin{table}[t]
\centering
\footnotesize
\setlength{\tabcolsep}{4pt}
\begin{tabular}{@{}lrrlr@{}}
\toprule
Game & $n$ & Actions & Runtime input $u_t$ & Train trans. \\
\midrule
Alien & 95 & 18 & Collision & 61.5M \\
Amidar & 84 & 10 & Random draw & 36.7M \\
Assault & 63 & 7 & Random draw & 16.2M \\
Asterix & 76 & 9 & -- & 14.6M \\
Bank Heist$^{\ast}$ & 54 & 18 & -- & 77.9M \\
Battle Zone & 75\,+\,13 & 18 & Random draws & 129.4M \\
Boxing & 47 & 18 & -- & 58.8M \\
Breakout$^{\dagger}$ & 62 & 4 & -- & 53.8M \\
Chopper Command & 73 & 18 & -- & 80.7M \\
Crazy Climber & 97 & 9 & -- & 66.2M \\
Demon Attack & 80 & 6 & Collision & 61.5M \\
Freeway & 40 & 3 & -- & 6.7M \\
Frostbite & 80 & 18 & -- & 59.5M \\
Gopher & 70 & 8 & -- & 55.6M \\
H.E.R.O. & 57 & 18 & Video-chip fields & 70.9M \\
James Bond & 83 & 18 & Random draws & 80.2M \\
Kangaroo & 80 & 18 & -- & 69.8M \\
Krull & 94 & 18 & Collision + chip & 80.9M \\
Kung-Fu Master & 73 & 14 & Collision & 65.8M \\
Ms.\ Pac-Man & 92 & 9 & Random draws & 61.4M \\
Pong$^{\dagger}$ & 18 & 6 & -- & 55.1M \\
Private Eye$^{\ast}$ & 51 & 18 & -- & 87.3M \\
Q*bert & 118 & 6 & Collision & 54.0M \\
Road Runner & 87 & 18 & Collision & 79.2M \\
Seaquest & 58 & 18 & -- & 61.3M \\
Up'n Down & 62 & 6 & -- & 70.7M \\
\bottomrule
\end{tabular}
\caption{\textbf{Per-game state size, runtime inputs, and dataset scale across all 26 models.} $n$: predicted state bytes (75 state + 13 intra-frame auxiliary bytes in \game{Battle Zone}; \cref{app:battlezone}). \emph{Train trans.}: total training transitions. $^{\ast}$~Data collection includes an RL player alongside the planner (\cref{sec:improve}). $^{\dagger}$~The 4-byte paddle register is predicted inside $x_t$.}
\label{tab:protocol}
\end{table}

\noindent\textbf{Evaluation horizon and external policy families.}
Test episodes are recorded in the emulator and executed in the learned model under the recorded actions (and $u_t$ where applicable) up to game over or a unified 20,000-frame evaluation horizon from reset.
Because closed-loop execution matches the emulator identically prior to its first error ($\hat{x}_t = x_t$), the first closed-loop failure equals the first teacher-forced single-step error along the trajectory; we use this equivalence for batched fp32 evaluation (TF32 disabled) and verified exact frame-for-frame agreement against sequential closed-loop rollouts in ten games (\game{Battle Zone} executes its sequential multi-pass loop per frame).

Alongside 256 same-policy held-out episodes per game, we evaluate 665 external episodes per game across four complete families: DIAMOND~\cite{alonso2024diamond} (256 sampled episodes), IRIS~\cite{micheli2023iris} (256 episodes at temperature 0.5), DQN~\cite{mnih2015dqn} from Atari Agents~\cite{gogianu2022agents} (51 episodes: 3 seeds $\times$ 17 checkpoints, $\epsilon=0.001$), and PPO~\cite{schulman2017ppo} from CleanRL~\cite{huang2022cleanrl} (102 episodes: 3 seeds $\times$ 34 sampled episodes), plus three 16-game families from Atari Agents (\cref{app:families}).
All external agents select actions at 60\,Hz using their original observation preprocessing and histories spaced four frames apart, without sticky actions or initial no-ops.
None of the seven reported external families contributed training data.

\section{Model, Training, and Data}
\label{app:training}

\noindent\textbf{Model.}
We implement $f_\theta$ as an 8-layer Transformer~\cite{vaswani2017attention} ($d=512$, 8 heads, SwiGLU with $4\times$ expansion, pre-RMSNorm, normalized queries and keys, zero dropout, and fp32 full attention residuals~\cite{kimi2026attnres} across depth).
The input sequence contains one token per state byte ($n$ tokens) plus 4 learned register tokens, with bidirectional self-attention within the frame.
Each byte token sums a shared value embedding ($v\in\{0,\ldots,255\}$) and a learned byte-identity embedding ($i\in\{1,\ldots,n\}$).
A per-frame context vector---the action embedding $a_t$ plus, when $u_t$ has $m>0$ slots, the $1/\sqrt{m}$-scaled sum of 64-dimensional per-slot embeddings projected to $d$---is added to every token.
A shared linear head emits 256 logits per state byte (33.9--34.1M parameters for 25 games; 38.4M for \game{Battle Zone}).
All games except \game{Battle Zone} (\cref{app:battlezone}) predict every next-state byte in a single forward pass.

\noindent\textbf{Optimization.}
Models are trained purely with single-step teacher-forced cross-entropy (\cref{eq:state_loss}), with no multi-step unrolling, scheduled sampling, or noise augmentation.
We use Muon~\cite{jordan2024muon} (lr 0.02) on hidden matrices and AdamW ($3\times10^{-4}$, $\beta=(0.9,0.95)$) on embeddings, norms, and output projections, with zero weight decay, gradient clipping 1.0, 4\% linear warm-up, linear decay to 5\% over the final 20\%, global batch size 4,096, bfloat16 autocast, and EMA weights (decay 0.999; evaluated in fp32).
Most models train for 60k steps (up to 100k--200k steps on harder games).

\noindent\textbf{Data collection.}
Training transitions are collected in three stages:
\begin{enumerate}[leftmargin=*,nosep]
  \item \emph{Deep play and branching.} An emulator-based MPC planner (horizon 128, commit 4, survival-first scoring with emulator reward) builds a trajectory bank (1,024 training, 512 dev, 256 final episodes up to 20,000 frames, mixing the planner and three $\epsilon$-noisy variants). From bank states we branch shorter rollouts (256 frames) and a larger candidate pool (2,048 frames) switching among the planner, noisy variants, random single-frame actions, and 1--32-frame random action macros.
  \item \emph{Key-state selection.} A teacher model scores the pool and selects 262,144 key states per round ($10\times$ at large scale) enriched for uncertain predictions and rarely changing bytes; play restarted from selected states exhibits 50--140$\times$ higher teacher error density than natural play.
  \item \emph{All-action expansion.} At key states only, the emulator executes every legal action for one step.
\end{enumerate}
The planner uses emulator reward to reach late-game states; neither the state audit, key-state selection, nor world-model supervision inspects the game's code or reward.
In \game{Bank Heist} and \game{Private Eye}, trajectories from a separate RL player are included alongside the planner (\cref{sec:improve}).
Final datasets contain 6.7M--129.4M transitions (\cref{tab:protocol}), with zero full-state determinism conflicts ($(x_t,a_t,u_t)\to x_{t+1}$) in every training dataset. All final evaluation episodes were excluded from data collection, state selection, targeted coverage interventions, and model selection. Diagnostic interventions are reported separately from the main benchmark.

\section{Failure Case: Intra-Frame Computation in Battle Zone}
\label{app:battlezone}

Across 25 of the 26 games, a single forward pass of our 8-layer Transformer reaches parts-per-million single-step accuracy (\cref{tab:stepacc}).
\game{Battle Zone}---a first-person 3D tank game implemented on an 8-bit CPU without hardware multiplication or division---is our sharpest failure case for single-pass execution and delineates a computational-depth boundary of fixed-depth world models.

\noindent\textbf{Why a single forward pass fails.}
Trained with the standard single-pass architecture for 100k steps on 80.7M transitions, the \game{Battle Zone} model reached only 28.9\% (74/256) same-policy whole-episode exactness (421 single-step errors across 5.09M frames) and 47.5\% across the four external families (48.0\% \game{DIAMOND}, 52.0\% \game{IRIS}, 47.1\% \game{DQN}, 35.3\% \game{PPO}).
Unlike coverage failures elsewhere in the benchmark, these errors also occurred on training-distribution states, indicating a fitting bottleneck in intra-frame computation rather than unseen states.
Tracing failed transitions against the emulator revealed three distinct sequential bottlenecks executed within a single 60\,Hz frame:
\begin{enumerate}[leftmargin=*,nosep]
  \item \emph{Multi-step fixed-point arithmetic.} To render 3D targets, each frame computes a perspective projection (\texttt{RAM1}) via 16-bit normalized integer division over a 4-byte world-coordinate record (\texttt{RAM86}--\texttt{RAM89}) with one's-complement rounding and overflow halving (even exact integer $\lfloor 128 X / D \rfloor$ matches the game's routine on only 82.7\% of projection frames), alongside two-byte \texttt{atan2} table-lookup bearings (\texttt{RAM71}, \texttt{RAM79}) evaluated on coordinates updated earlier in the same frame. Because value embeddings treat $0$--$255$ as unordered symbols and the 4-byte projection record repeats on only 1.0\% of held-out projection frames, a single pass produces frequent off-by-one rounding errors. On a 256-game diagnostic scan (1.28M frames), these three derived arithmetic bytes alone accounted for 68\% (160/236) of all single-step errors of the single-pass model.
  \item \emph{Cross-routine CPU carry-flag propagation.} Factoring out projection and \texttt{atan2} exposed a subtler sequential dependency: the enemy AI distance calculation adds $|x_{\text{hi}}|+|y_{\text{hi}}|$ via a 6502 \texttt{ADC} instruction without clearing the carry flag (\texttt{CLC}) beforehand. Whenever $|x_{\text{hi}}|+|y_{\text{hi}}|$ lands one unit below a behavioral threshold (29 or 69), the enemy's discrete action branch depends on the stale carry flag left behind by whichever instruction executed last earlier in the frame (over 20 distinct setter instructions across another object's update); a second \texttt{ADC}-without-\texttt{CLC} site affects a timed counter (\texttt{RAM32}). In the post-arithmetic model's remaining 254 same-policy errors, stale-carry boundary branches accounted for 109 errors (43\%) and the first error of 61 of 159 failing episodes.
  \item \emph{Same-frame write-then-test logic.} Enemy--enemy collision checks ($|x_A - x_B| < 7$ and $|y_A - y_B| < 7$) evaluate coordinates \emph{after} that frame's motion updates (22/254 post-arithmetic errors), and projectile range-limit wraps interact sequentially with player rotation and translation within the same step (31/254 errors).
\end{enumerate}

\noindent\textbf{Multi-pass decomposition and remaining failures.}
To test whether these failures stem from intra-frame sequential depth, we reuse the same 8-layer Transformer in up to 7 sequential passes within a frame, adding 13 auxiliary scratchpad bytes supervised from the emulator during training only (7 arithmetic intermediates---update gates, shift count, normalized operands, and quotient---plus 6 boundary and collision hint bytes for conditional redo passes; averaging 1.67--2.09 model calls per frame).
At test time, no auxiliary inputs are provided; the model receives only $a_t$ and the random-draw outcomes, reading its own auxiliary outputs across passes.

Factoring out intra-frame computation produces a stepwise recovery:
\begin{itemize}[leftmargin=*,nosep]
  \item \emph{Single-pass baseline (100k steps):} 28.9\% (74/256) same-policy exactness (421 errors); 48.0\% \game{DIAMOND}, 52.0\% \game{IRIS}, 47.1\% \game{DQN}, 35.3\% \game{PPO} (47.5\% external).
  \item \emph{+ Arithmetic passes (7 helpers, up to 4 passes, 140k steps):} eliminates nearly all projection/\texttt{atan2}-only errors (160$\to$0 on diagnostic games; 1/254 on same-policy), lifting same-policy exactness to 37.9\% (97/256, 254 errors) and \game{DIAMOND} to 76.6\% (196/256).
  \item \emph{+ Stale-carry and collision redo passes (13 helpers, up to 7 passes, 200k steps from scratch; \cref{tab:main} model):} lifts same-policy exactness to 73.8\% (189/256, 81 errors) and external exactness to 91.7\% (96.9\% \game{DIAMOND}, 91.0\% \game{IRIS}, 86.3\% \game{DQN}, 83.3\% \game{PPO}). Evaluating only Pass~0 of the same trained weights drops exactness back to 20.7\% (53/256) same-policy and 47.7\% (122/256) \game{DIAMOND}, confirming that the gain comes from multi-pass execution.
\end{itemize}
Even with 7 passes and 129.4M transitions, \game{Battle Zone} remains our hardest game on same-policy evaluation (81 single-step errors across 5.09M frames): arithmetic-only errors fall to 3 of 81 (2 projection, 1 bearing), while the residual tail consists mainly of scattered off-by-one/two errors in multi-byte enemy movement and heading updates (53 of 81 rows).
Overall, \game{Battle Zone} illustrates that while a fixed single-pass Transformer suffices for 25 Atari games, deep intra-frame sequential logic (fixed-point arithmetic, carry propagation, and chained write-then-test branches) hits a depth limit that requires explicit multi-step computation within each frame.

\section{Renderers}
\label{app:render}

The renderer is a memoryless network mapping predicted state bytes to the native $210\times 160$ frame via per-pixel 128-way palette classification, reading only the screen-affecting bytes identified by single-byte emulator perturbations (on the Atari 2600, the screen depends on state bytes alone).

\noindent\textbf{Architecture and training.}
Each byte token sums learned identity and 256-way value embeddings, projected 8-bit features, and sinusoidal features matching the screen's 2D RoPE frequencies, followed by 2 self-attention blocks (width 256, 4 heads).
The screen is partitioned into $8\times 8$ cells (\game{Seaquest}, \game{Asterix}, \game{Frostbite}) or $4\times 4$ cells (\game{Crazy Climber}); learned 2D-RoPE cell queries cross-attend to byte tokens in 3 blocks, followed by two residual $3\times 3$ convolutional blocks on the cell grid and a 128-way linear head per pixel (8.6--10.7M parameters, $\approx 7$\,GFLOP/frame).
Where a frame reflects values overwritten during the step (\game{Crazy Climber}), the renderer reads $(x_t, x_{t+1})$ without recurrent state.
Training pairs are generated online by independently resampling screen bytes over their natural-play support (with probability $p=1$ or $p\sim U(0,1)$) and stepping 2--5 random-action frames, mixing 30\% hard-frame restarts, and optimizing per-pixel cross-entropy with AdamW ($\beta=(0.9,0.95)$, weight decay 0.01, batch 256, lr $3\times 10^{-4}$--$6\times 10^{-4}$, up to 240k steps).

\noindent\textbf{Closed-loop rendering accuracy.}
Over 32 open-loop episodes driven by trained pixel-PPO agents in the four games of \cref{fig:teaser} (\cref{tab:pixel-ppo}), rendered observation frames are 100.0\% pixel-exact in \game{Seaquest}, 99.9--100.0\% in \game{Frostbite}, 99.1--99.6\% in \game{Asterix}, and 95.6--95.7\% in \game{Crazy Climber}, with at most 0.03\% mean pixel difference on $84\times 84$ agent inputs.
The \game{Freeway} whole-episode pixel result of \cref{sec:long} (256/256 state-exact 8,191-frame episodes; 235/256 pixel-identical across 2.10M frames, all 29 pixel errors on state-exact steps) uses a 12-layer width-512 DiT-style renderer (42.5M parameters, $8\times 8$ patches with 2D RoPE).

\section{Additional Per-Game Results}
\label{app:families}

\noindent\textbf{Three additional 16-game external policy families.}
\Cref{tab:families} reports whole-episode state exactness under the unified 20,000-frame horizon for three additional Atari Agents~\cite{gogianu2022agents} families: M-DQN~\cite{vieillard2020mdqn} (51 episodes: 3 seeds $\times$ 17 checkpoints), C51~\cite{bellemare2017c51} (51 episodes; 49 in \game{Crazy Climber}, where seed 0 has 15 published checkpoints), and DQN (Adam) (34 episodes: 2 seeds $\times$ 17 checkpoints).
Aggregates are 87.0\% (M-DQN), 87.3\% (DQN-Adam), and 76.4\% (C51), with lower C51 exactness concentrated in games where C51 reaches much higher scores and later stages than the training planner (e.g., \game{H.E.R.O.}, \game{Seaquest}) and on a high-score display byte in \game{Kangaroo}.

\begin{table}[h]
\centering
\footnotesize
\setlength{\tabcolsep}{6pt}
\begin{tabular}{@{}lrrr@{}}
\toprule
Game & M-DQN & C51 & DQN (Adam) \\
\midrule
Alien & 50/51 & 49/51 & 33/34 \\
Amidar & 45/51 & -- & -- \\
Assault & -- & -- & -- \\
Asterix & 49/51 & 49/51 & 32/34 \\
Bank Heist & 20/51 & -- & -- \\
Battle Zone & -- & -- & -- \\
Boxing & -- & 46/51 & 33/34 \\
Breakout & 51/51 & 51/51 & 33/34 \\
Chopper Command & 45/51 & 48/51 & 28/34 \\
Crazy Climber & -- & 33/49 & 31/34 \\
Demon Attack & 51/51 & -- & -- \\
Freeway & -- & 51/51 & 34/34 \\
Frostbite & 50/51 & 24/51 & 25/34 \\
Gopher & -- & -- & -- \\
H.E.R.O. & -- & 9/51 & 28/34 \\
James Bond & 51/51 & 27/51 & 30/34 \\
Kangaroo & 1/51 & 20/51 & 11/34 \\
Krull & -- & -- & -- \\
Kung-Fu Master & 50/51 & -- & -- \\
Ms.\ Pac-Man & -- & -- & -- \\
Pong & 51/51 & 51/51 & 34/34 \\
Private Eye & 51/51 & 26/51 & 23/34 \\
Q*bert & 46/51 & 50/51 & 33/34 \\
Road Runner & -- & -- & -- \\
Seaquest & 48/51 & 37/51 & 34/34 \\
Up'n Down & 51/51 & 51/51 & 33/34 \\
\midrule
Total & 710/816 & 622/814 & 475/544 \\
\% exact & 87.0 & 76.4 & 87.3 \\
\bottomrule
\end{tabular}
\caption{Whole-episode state exactness under the 20,000-frame horizon for three additional 16-game Atari Agents policy families (``--'' marks games without published checkpoints; \game{Crazy Climber} C51 has 15 checkpoints for seed 0).}
\label{tab:families}
\end{table}

\noindent\textbf{Same-policy single-step accuracy across all 26 games.}
\Cref{tab:stepacc} reports per-game teacher-forced single-step exactness on the 256 same-policy held-out episodes per game: across 82,422,997 frames, 466 transitions err (99.9994\% exact; median game 99.9997\%, every game $\ge 99.996\%$).

\begin{table}[h]
\centering
\footnotesize
\setlength{\tabcolsep}{6pt}
\begin{tabular}{@{}lrrr@{}}
\toprule
Game & Wrong & Frames & Exact (\%) \\
\midrule
Alien & 23 & 3,846,943 & 99.9994 \\
Amidar & 9 & 4,970,436 & 99.9998 \\
Assault & 9 & 3,240,380 & 99.9997 \\
Asterix & 0 & 3,068,251 & 100 \\
Bank Heist & 5 & 1,405,135 & 99.9996 \\
Battle Zone & 81 & 5,087,122 & 99.9984 \\
Boxing & 3 & 1,681,239 & 99.9998 \\
Breakout & 0 & 4,587,439 & 100 \\
Chopper Command & 24 & 5,087,961 & 99.9995 \\
Crazy Climber & 25 & 4,031,292 & 99.9994 \\
Demon Attack & 10 & 3,614,858 & 99.9997 \\
Freeway & 0 & 2,097,152 & 100 \\
Frostbite & 40 & 1,236,925 & 99.9968 \\
Gopher & 1 & 2,670,755 & 99.9999 \\
H.E.R.O. & 3 & 4,299,924 & 99.9999 \\
James Bond & 137 & 3,602,910 & 99.9962 \\
Kangaroo & 3 & 2,092,071 & 99.9999 \\
Krull & 11 & 1,899,202 & 99.9994 \\
Kung-Fu Master & 5 & 1,437,573 & 99.9997 \\
Ms.\ Pac-Man & 7 & 3,786,896 & 99.9998 \\
Pong & 0 & 3,103,693 & 100 \\
Private Eye & 14 & 2,761,984 & 99.9995 \\
Q*bert & 6 & 2,841,387 & 99.9998 \\
Road Runner & 18 & 2,760,095 & 99.9993 \\
Seaquest & 3 & 3,201,882 & 99.9999 \\
Up'n Down & 29 & 4,009,492 & 99.9993 \\
\midrule
Median game & -- & -- & 99.9997 \\
Games $\ge$ 99.99\% & -- & -- & 26/26 \\
Games $\ge$ 99.999\% & -- & -- & 23/26 \\
All 26 games (pooled) & 466 & 82,422,997 & 99.9994 \\
\bottomrule
\end{tabular}
\caption{Same-policy held-out single-step state exactness per game over 256 episodes per game (100 denotes zero errors; \game{Gopher} has 1 error in 2.67M frames).}
\label{tab:stepacc}
\end{table}

\noindent\textbf{Exactness under agents trained inside the learned world} (\cref{sec:simuse}).
Driven open-loop by trained seed-0 PPO agents over uncapped full episodes (32 episodes each for ALE-trained and WM-trained agents), the learned world matches the emulator's state on every step in 746/896 episodes of the 14 autonomous games and 659/768 episodes of the 12 conditional games, and reward and termination readouts agree with ALE on all but 3 of 14.07M checked steps.

\section{Reference Time Scales of Existing Pixel World Models}
\label{app:diamond}

We evaluate official Atari-100k checkpoints of DIAMOND~\cite{alonso2024diamond} and IRIS~\cite{micheli2023iris} on 12 autonomous games (\game{Asterix}, \game{Bank Heist}, \game{Boxing}, \game{Breakout}, \game{Crazy Climber}, \game{Freeway}, \game{Frostbite}, \game{Gopher}, \game{Kangaroo}, \game{Pong}, \game{Seaquest}, \game{Up'n Down}).
DIAMOND's agent plays four episodes per game in DIAMOND's frame-skip-4 environment, and all three world models roll out the recorded actions up to 2,500 agent steps (10,000 frames), clipped to the shortest of the four episodes: DIAMOND starts from four real $64\times 64$ frames, IRIS from the first frame's tokens, and ours from the first frame's state with each action repeated across its four 60\,Hz frames.

\noindent\textbf{State probe.}
Per game, a 4-layer CNN probe (stride-2 channels 64, 128, 256, $3\times 3$ conv 256, 1,024-unit GELU MLP, 256-way per varying byte; trained 8,000 steps with AdamW lr $10^{-3}$ on 12 separate real episodes of the same agent) reads visible state bytes from generated $64\times 64$ frames.
A byte is kept with the smallest tolerance $\tau\in\{0,1,2,4,8\}$ satisfying $|\hat{v}-v|\le\tau$ on $\ge 97\%$ of real frames, central 95\% range $\ge 4\tau+1$, modal value $<95\%$, and zero false alarms on the real episodes (1--51 bytes/game).
A rollout loses state at the first of 8 consecutive agent steps where any kept byte exceeds $\tau$ (for ours, $\tau=0$ across the full state $x_t$).

\noindent\textbf{Result.}
DIAMOND loses state after a median of 4.7\,s (34/48 episodes within 10\,s; max 23.5\,s) and IRIS after 2.0\,s (45/48 within 10\,s; max 16.5\,s); each finishes one \game{Up'n Down} episode (1 probed byte).
Ours preserves exact state to the end in 47/48 episodes (one \game{Kangaroo} exception).
This measurement provides a reference time scale illustrating the reliability gap between existing Atari-100k pixel world models and simulator-grade execution; the two regimes differ substantially in supervision (state vs.\ pixels) and data budget and are not intended as a sample-efficiency benchmark.

\section{Memory Versus a Trained Context}
\label{app:context}

To complement the observation-ambiguity lower bound of \cref{sec:mem-findings}, we run a controlled comparison in \game{Seaquest} between carrying explicit persistent state and predicting from a $K$-step window of on-screen bytes, holding network architecture, per-step compute, data (21M base transitions with true histories), and training budget (6,000 steps, single seed) fixed.

For each of the last $K\in\{1,4,16\}$ steps, the context model observes every state byte affecting that frame's rendered screen and a 257th ``hidden'' token for every byte not drawn in that frame (roughly half of the 58 bytes per frame), predicts the next 257-way observation, and slides its own predictions into the window in closed loop.
To match token count ($n+4$) and per-step compute across all $K$, each byte token sums per-lag value embeddings over the $K$ steps and the context vector sums embeddings of $a_{t-K+1:t}$.
The memory model observes and predicts all 58 bytes.

\begin{table}[h]
\centering
\footnotesize
\setlength{\tabcolsep}{3pt}
\resizebox{\linewidth}{!}{%
\begin{tabular}{@{}lrrrrrrr@{}}
\toprule
 & & \multicolumn{3}{c}{Single-step error} & \multicolumn{3}{c}{First error (frame)} \\
\cmidrule(lr){3-5}\cmidrule(lr){6-8}
Model carries & Bound & Same & DIAM. & SF & Same & DIAM. & SF \\
\midrule
State (memory) & $0$ & $2.5\times10^{-3}$ & $1.0\times10^{-3}$ & $1.4\times10^{-3}$ & 552 & 820 & 614 \\
Context, $K=1$ & $3.0\times10^{-4}$ & $2.2\times10^{-1}$ & $2.7\times10^{-1}$ & $2.9\times10^{-1}$ & 324 & 534 & 417 \\
Context, $K=4$ & $8.1\times10^{-6}$ & $3.3\times10^{-2}$ & $6.5\times10^{-2}$ & $6.4\times10^{-2}$ & 393 & 728 & 460 \\
Context, $K=16$ & $7.2\times10^{-7}$ & $1.2\times10^{-2}$ & $9.9\times10^{-3}$ & $1.6\times10^{-2}$ & 362 & 721 & 512 \\
\bottomrule
\end{tabular}}
\caption{\textbf{Controlled comparison of persistent state vs.\ a trained observation context in \game{Seaquest} (6,000 steps, matched compute, single seed).} \emph{Bound}: conservative empirical lower bound on per-frame error over 27.8M transitions (counting only repeated $K$-step windows; not directly comparable with RGB frames in \cref{fig:ablation}a). \emph{Single-step error}: teacher-forced error rate. \emph{First error}: median frame of first closed-loop error across same-policy, DIAMOND, and Sample Factory test episodes.}
\label{tab:context}
\end{table}

In this controlled comparison, explicit persistent state substantially improves learnability and execution reliability under matched computational budgets, reducing single-step error by 5--260$\times$ and delaying the first closed-loop error on every test set (\cref{tab:context}), even though the state model is scored on all 58 bytes while context models are scored only on visible bytes.
Because the empirical conflict bound counts only repeated $K$-step windows in 27.8M rows, it is a conservative finite-sample lower bound. The trained context error ($1.2\times10^{-2}$ at $K=16$) exceeds this bound by four orders of magnitude, so the gap is not attributable to observational ambiguity alone; representation and optimization, including the additive aggregation of the $K$ lags used to match compute, also contribute.

\section{Matched Continuous-State Control}
\label{app:regression}

The control of \cref{sec:discrete-findings} isolates output loss and feedback mode on \game{Freeway} and \game{Seaquest} (single seed) by freezing the value embedding table $E\in\mathbb{R}^{256\times d}$ at random initialization and mapping each byte's final hidden state to a code vector $u\in\mathbb{R}^d$.
The \emph{analog} arm minimizes normalized MSE $\|u-E_y\|^2/\overline{\|E\|^2}$; the \emph{digital} arm computes $\mathrm{logit}_v=-\beta\|u-E_v\|^2$ (learned $\beta$) and minimizes cross-entropy.
Backbone, data, optimizer, batch size (4,096), training length (60k steps), and EMA schedule match the main models; EMA snapshots at 5k, 20k, and 60k steps are evaluated via nearest-code readout under either \emph{decided-code} feedback ($E[\hat{v}]$) or \emph{raw} continuous feedback ($u$ for analog; $\mathrm{softmax}\cdot E$ for digital).
Feedback stability is isolated on each episode's longest \emph{clean stretch} (256--4,096 consecutive frames with zero teacher-forced error), where decided-code feedback is exact by construction.

\noindent\textbf{Single-step accuracy under the matched recipe.}
At 60k steps with decided-code feedback, the digital arm finishes 256/256, 159/159, and 256/256 \game{Freeway} episodes exactly (same-policy, Sample Factory, DIAMOND; 0 wrong steps) vs.\ 0/256, 0/159, and 0/256 for analog (259, 163, 282 wrong steps); in \game{Seaquest}, digital finishes 245/256, 113/114, and 255/256 vs.\ 3/256, 23/114, and 8/256 for analog.

\noindent\textbf{Contraction onto discrete attractors.}
On noise-free clean stretches, raw continuous feedback of the analog arm stays exact in 0, 664, and 671 of 671 \game{Freeway} stretches at 5k, 20k, and 60k steps (median $\|u-E_{\text{true}}\|$ falling from 1.86 to 0.12 and 0.002; median one-step perturbation gain from 0.21 to 0.091 and 0.024) and in 363 and 580 of 626 \game{Seaquest} stretches at 20k and 60k steps (no stretch reaches 256 steps at 5k).
Thus raw continuous feedback avoids drift to the extent that training turns the dynamics into an approximate contractive attractor around the discrete codes: a sufficiently trained continuous model can execute stably without hard discretization (671/671 \game{Freeway} stretches at 60k). Stable execution therefore requires error-correcting dynamics, which emerge naturally around discrete state attractors: explicit discretization provides error correction by construction, and cross-entropy forms sharp, contractive dynamics earlier and more strongly than regression.
Cross-entropy induces much stronger contraction far earlier: the digital arm's soft feedback $\mathrm{softmax}\cdot E$ already has perturbation gain $\le 9\times 10^{-8}$ at 5k steps (exact in 668/671 \game{Freeway} and 529/626 \game{Seaquest} stretches at 5k, and 100\% from 20k onward), while explicit discretization enforces gain $0$ below the decision margin by construction.
Under per-step Gaussian noise on 64 clean \game{Freeway} stretches, the 20k analog arm drops from 64/64 (decided) to 20/64 (raw) at $\sigma=0.1$ and from 60/64 to 1/64 at $\sigma=0.2$ (\cref{fig:ablation}c).
At 60k steps, the digital arm stays exact in 64/64 stretches at $\sigma=0.6$ in both games, whereas the analog arm fails all 64/64 at $\sigma=0.4$ under either feedback.

\section{Noise Injection in the Main Models}
\label{app:noise}

This section documents the noise protocol, per-model outcomes (\cref{tab:noise}, \cref{app:tables}), and output-sharpness statistics behind \cref{sec:discrete-findings}.

\noindent\textbf{Protocol and hard vs.\ soft feedback.}
Across 24 \cref{tab:main} models (all single-pass models except \game{Demon Attack}; multi-pass \game{Battle Zone} is excluded), we roll out 32 held-out episodes up to 8,192 frames each, injecting isotropic Gaussian noise of standard deviation $\sigma$ times the mean embedding norm into every fed-back byte embedding at every step, comparing \emph{hard} ($E[\hat{v}]$) against \emph{soft} ($\mathrm{softmax}\cdot E$) feedback.
At $\sigma=0$, soft feedback matches hard feedback on all 24 models; under noise, hard feedback preserves noiseless exact counts in 20/24 models at $\sigma=0.2$ and 7/24 at $\sigma=0.4$, while soft feedback stays closely aligned (\cref{tab:noise}).

\noindent\textbf{Perturbation attenuation and flip-rate correlation.}
On 16,384 perturbed teacher-forced steps per model, a perturbation that flips no decision is attenuated in a single forward pass by a median factor of $3\times 10^{-9}$ on the soft output embedding (at both $\sigma=0.1$ and $\sigma=0.4$; hard \texttt{argmax} leaves zero residual whenever no decision flips).
Using the empirical single-step decision flip rate $f$, the drift-free survival proxy $\sum_{e=1}^{32}(1-f)^{L_e}$ correlates strongly with observed hard-feedback exact counts across all 24 models and $\sigma\in\{0.4,0.6,0.8\}$ (Pearson $r=0.96$), consistent with failure occurring at discrete decision flips rather than sub-threshold drift accumulation.

\noindent\textbf{Output sharpness and decision margins.}
Across 156.5M correct teacher-forced steps on held-out test sets (same-policy, Sample Factory, and DIAMOND; 24 models), the soft output embedding lies within $10^{-6}$ (relative to mean embedding norm, max over bytes) of the decided code in 96.7\% of steps and within $10^{-3}$ in 99.6\%, with median top-1 vs.\ top-2 logit margin 18.4.
Among 241 training-policy first errors, 98\% (236) lie in the lowest 1\% of steps by margin (95\% in the lowest 0.1\%), whereas on diagnostic agent episodes only 42\% of first errors (735 Sample Factory, 436 DIAMOND) fall in the lowest 0.1\%, reflecting high-confidence errors on uncovered transitions (\cref{sec:coverage-findings}).

\section{First-Error Census and Coverage Repairs}
\label{app:census}

\noindent\textbf{Diagnostic census (\cref{tab:census}).}
The diagnostic census of \cref{fig:dissect}a and \cref{tab:census} covers 13 games (\game{Alien}, \game{Bank Heist}, \game{Boxing}, \game{Breakout}, \game{Crazy Climber}, \game{Frostbite}, \game{Gopher}, \game{Krull}, \game{Kung-Fu Master}, \game{Private Eye}, \game{Q*bert}, \game{Road Runner}, \game{Seaquest}) across 4,920 Sample Factory~\cite{petrenko2020sf} and DIAMOND episodes (949 failing episodes; 26 game--agent sets).
At each first error (splitting credit equally across simultaneous wrong bytes) and on 400 random correct pre-error rows per set, we identify local \emph{causes} of the target byte in the full emulator state by perturbing each state byte individually ($s\pm 1$ and two natural values) and testing all legal actions.
We count exact occurrences of the visible cause values in the model's 54--80M training rows and assign five mutually exclusive categories: (1)~seen $<10$ times (\emph{new to training}), (2)~at least one cause outside the model's inputs (\emph{partly not among the inputs}), (3)~seen $\ge 10$ times with $<99\%$ outcome consistency (\emph{seen, outcomes inconsistent}), (4)~no single-byte perturbation changed the target (\emph{not found by perturbation}), or (5)~seen $\ge 10$ times, all causes visible, and $\ge 99\%$ consistent (\emph{covered}).
Because single-byte perturbations capture only single-variable sensitivities, a local cause subset can appear incomplete or inconsistent even when full-state transitions $(x_t,a_t,u_t)\to x_{t+1}$ are deterministic.

\begin{table}[h]
\centering
\footnotesize
\setlength{\tabcolsep}{4pt}
\resizebox{\linewidth}{!}{%
\begin{tabular}{@{}lrrr@{}}
\toprule
Causes & First err. & Correct & Err.\ rate \\
\midrule
new to training ($<$10 times) & 44\% & 3\% & $9.1\times10^{-5}$ \\
partly not among the inputs & 37\% & 43\% & $4.6\times10^{-6}$ \\
seen, outcomes inconsistent & 8\% & 16\% & $4.0\times10^{-7}$ \\
not found by perturbation & 7\% & 0\% & -- \\
seen, among inputs, consistent (\emph{covered}) & 4\% & 37\% & $2.3\times10^{-7}$ \\
\bottomrule
\end{tabular}}
\caption{\textbf{Where first errors occur in the 13-game diagnostic set} (949 failing Sample Factory and DIAMOND episodes). \emph{First err.}\ and \emph{Correct}: share of first errors and correct changing-byte predictions (columns may not sum to 100\% due to rounding); \emph{Err.\ rate}: per-prediction first-error probability.}
\label{tab:census}
\end{table}

\noindent\textbf{Coverage repairs (\cref{tab:repair}).}
\Cref{tab:repair} summarizes the three targeted coverage interventions of \cref{sec:teach,sec:improve}.
In \game{Q*bert} and \game{Kangaroo}, matched controls add equal volumes of perturbed rows without covering the target interaction.
The \game{Kangaroo} intervention (splitting failing episodes in half for training vs.\ evaluation) is a standalone diagnostic experiment and is not used in the \cref{tab:main} model.
In \game{Bank Heist}, mixing trajectories from a separate RL player into one-fifth of training data raises whole-episode exactness across 460 external \game{IRIS} (256), \game{DQN} (51), \game{M-DQN} (51), and \game{PPO} (102) episodes from 111/460 (24.1\%) to 405/460 (88.0\%).

\begin{table}[h]
\centering
\scriptsize
\setlength{\tabcolsep}{2pt}
\resizebox{\linewidth}{!}{%
\begin{tabular}{@{}llr@{\,$\to$\,}l@{}}
\toprule
Game: failure & Added coverage & \multicolumn{2}{c}{Before $\to$ after} \\
\midrule
Q*bert: timer swap & +4.4\% swaps, random timers & 396 & 0 wrong of 406 \\
Kangaroo$^{\dagger}$: bottom-floor event & states from half of failing eps. & 107 & 0 wrong of 118 \\
Bank Heist: late cities & RL agent as data policy & 24.1 & 88.0\% exact \\
\bottomrule
\end{tabular}}
\caption{\textbf{Covering an interaction removes its failures.} Matched controls: \game{Q*bert}, equal ordinary perturbed rows leave 406/406 wrong; \game{Kangaroo}, synthesizing only the missing byte-value pair inside unrelated states leaves 106/118 wrong. $^{\dagger}$~Standalone diagnostic experiment (not used in the \cref{tab:main} model). \game{Bank Heist}: 460 external \textsc{IRIS}, \textsc{DQN}, \textsc{M-DQN}, and \textsc{PPO} episodes (20,000-frame horizon). Single seeds.}
\label{tab:repair}
\end{table}

\section{First-Error Census on the Main-Table Models}
\label{app:prospective}

We apply the same cause classification to all 25 single-pass \cref{tab:main} models on complete \game{IRIS}, \game{DQN}, and \game{PPO} episodes (75 game--family sets, 10,225 episodes, 77.1M transitions, 645 first errors, 400 random correct rows per set; multi-pass \game{Battle Zone} is excluded).

\begin{table}[h]
\centering
\footnotesize
\setlength{\tabcolsep}{4pt}
\resizebox{\linewidth}{!}{%
\begin{tabular}{@{}lrrr@{}}
\toprule
Causes & First err. & Correct & Err.\ rate \\
\midrule
new to training ($<$10 times) & 76\% & 7\% & $1.5\times10^{-5}$ \\
partly not among the inputs & 7\% & 32\% & $3.8\times10^{-7}$ \\
seen, outcomes inconsistent & 11\% & 25\% & $1.9\times10^{-7}$ \\
not found by perturbation & 2\% & 0\% & $1.7\times10^{-6}$ \\
seen, among inputs, consistent (\emph{covered}) & 5\% & 36\% & $6.7\times10^{-8}$ \\
\bottomrule
\end{tabular}}
\caption{\textbf{Where first errors occur in the 25 single-pass \cref{tab:main} models} (645 first errors under \game{IRIS}, \game{DQN}, and \game{PPO}). Columns as in \cref{tab:census} (percentages sum to 101\%/100\% due to rounding).}
\label{tab:census-main}
\end{table}

Across these 645 first errors (\cref{tab:census-main}), 76\% occur on cause combinations new to training (\game{IRIS} 70\%, \game{DQN} 87\%, \game{PPO} 77\%) and 5\% on covered predictions---a $\sim 220\times$ higher first-error rate on new combinations ($1.5\times 10^{-5}$ vs.\ $6.7\times 10^{-8}$).

\section{Growth of the Q*bert Dependency}
\label{app:coverage}

In \game{Q*bert}, the two timers occupy \texttt{RAM53} and \texttt{RAM112}; during the swap regime, $y_{112} = x_{53}-1$ and $y_{53} = x_{112}$.
To track functional dependency emergence and unseen-pair generalization over training, we rerun the targeted model of \cref{sec:teach} (a 5.1M-transition base dataset plus 223,800 swap rows covering 62,835 distinct timer pairs, 4.4\% of training data, excluding every pair appearing in the 406 held-out test swaps) from the same initialization and evaluate intermediate EMA checkpoints (single seed).
At each checkpoint, we measure: (i)~errors on the 406 held-out swaps, (ii)~accuracy and cross-entropy on training-pair swaps and unseen held-out pairs, and (iii)~bidirectional interchange intervention rates---replacing \texttt{RAM112} with random values to test whether predicted \texttt{RAM53} follows the copy rule ($112\to 53$), and replacing \texttt{RAM53} to test whether predicted \texttt{RAM112} follows the decrement rule ($53\to 112$).

\begin{table}[h]
\centering
\footnotesize
\setlength{\tabcolsep}{4pt}
\resizebox{\linewidth}{!}{%
\begin{tabular}{@{}rrrrrrr@{}}
\toprule
 & Held-out & \multicolumn{2}{c}{Swap accuracy (\%)} & \multicolumn{2}{c}{Interchange (\%)} & Unseen \\
\cmidrule(lr){3-4}\cmidrule(lr){5-6}
Step & wrong (/406) & Train pairs & Unseen pairs & $112{\to}53$ & $53{\to}112$ & CE \\
\midrule
1,000 & 406 & 0.0 & 0.0 & 1.5 & 0.0 & 5.58 \\
3,500 & 406 & 0.0 & 0.0 & 0.0 & 0.0 & 5.54 \\
4,000 & 406 & 0.0 & 0.0 & 5.5 & 0.0 & 5.56 \\
4,500 & 404 & 2.5 & 0.5 & 38.7 & 75.6 & 4.33 \\
5,000 & 111 & 90.6 & 72.7 & 96.0 & 93.0 & 0.62 \\
5,500 & 18 & 100.0 & 95.6 & 100.0 & 98.3 & 0.07 \\
6,000 & 5 & 100.0 & 98.8 & 100.0 & 99.8 & 0.02 \\
6,500 & 0 & 100.0 & 100.0 & 100.0 & 100.0 & 0.006 \\
20,000 & 0 & 100.0 & 100.0 & 100.0 & 100.0 & $10^{-5}$ \\
\bottomrule
\end{tabular}}
\caption{\textbf{Emergence of the \game{Q*bert} timer-swap dependency over training} (EMA checkpoints, single seed). Training-pair and unseen held-out swap accuracies remain at 0\% through step 4,000 (cross-entropy $\approx \ln 256 \approx 5.55$) and rise together to 100\% between steps 4,500 and 6,500 as both directional interchange dependencies emerge.}
\label{tab:qbert-growth}
\end{table}

As shown in \cref{tab:qbert-growth}, accuracy on both training pairs and unseen held-out pairs remains at 0\% through step 4,000 and rises synchronously to 100\% between steps 4,500 and 6,500, accompanied by the emergence of both directional functional dependencies ($112\to 53$ and $53\to 112$).

\section{Agent Training Protocol and Full Per-Game Tables}
\label{app:tables}

\noindent\textbf{PPO setup and evaluation (\cref{sec:simuse}, \cref{fig:teaser}b, \cref{fig:running}b).}
We follow CleanRL's Atari PPO recipe~\cite{schulman2017ppo,huang2022cleanrl}: 10M agent steps (40M frames at frame skip 4), 512 parallel environments, rollout length 64, 4 epochs, 8 minibatches, Adam lr $2.5\times10^{-4}$ linearly annealed to 0, $\gamma=0.99$, GAE $\lambda=0.95$, clip 0.1, entropy 0.01, value coefficient 0.5, gradient clip 0.5, clipped rewards $\{-1,0,+1\}$, episodic life loss, and 0--29 initial random no-ops, with identical code and independent seeds (3 or 5 seeds) across the learned-world and ALE arms.
State-input PPO (\cref{tab:ppo-all}) encodes each byte of $x_t$ (no frame stacking) via a learned 16-dimensional (position, value) embedding, 8 binary bits, and $v/255$ into a 2-layer 512-unit ReLU MLP; pixel-input PPO (\cref{tab:pixel-ppo}) uses CleanRL's 3-layer Nature CNN on 4 stacked $84\times 84$ grayscale frames with identical NTSC luminance conversion and resizing from ALE or from our learned renderer.
Step rewards, lives, and game-over flags are decoded from predicted state bytes using ALE 0.10.1's RAM expressions~\cite{bellemare2013ale} (agreeing with ALE on all but 3 of 14.07M checked evaluation steps, all in \game{Q*bert}).
Each agent is evaluated zero-shot on 64 unclipped ALE episodes; \cref{tab:main} reports $(\bar{R}_{\text{WM}} - R_{\text{rand}}) / (\bar{R}_{\text{ALE}} - R_{\text{rand}})$ with bootstrap 95\% CIs over seeds (\game{Private Eye} is omitted because neither arm reliably exceeds random play).
Agents trained in the learned worlds achieve comparable returns when evaluated zero-shot in ALE, including in games with lower relative PPO scores (\cref{tab:ppo-all}).
On a single RTX 5090, a 10M-step pixel-PPO run takes 1.1--2.2\,h in the learned world plus renderer vs.\ 0.6--1.4\,h in ALE (\cref{tab:pixel-ppo}).
\Cref{tab:noise} provides the per-model noise-injection counts for \cref{app:noise}.

\begin{table*}[t]
\centering
\footnotesize
\setlength{\tabcolsep}{6pt}
\begin{tabular}{@{}lrrrrc@{}}
\toprule
 & \multicolumn{3}{c}{Mean PPO score $\pm$ SE (64 games/seed)} & & \\
\cmidrule(lr){2-4}
Game & WM-trained (ALE) & ALE-trained (ALE) & WM-trained (WM) & Ratio [95\% CI] & Seeds \\
\midrule
\multicolumn{6}{@{}l}{\emph{14 autonomous (action-only) games (zero emulator steps during WM agent training)}} \\
Asterix & $5{,}258 \pm 706$ & $4{,}823 \pm 291$ & $5{,}047 \pm 640$ & 1.09 [0.81, 1.37] & 3 \\
Bank Heist & $1{,}322 \pm 94$ & $1{,}302 \pm 111$ & $1{,}333 \pm 92$ & 1.02 [0.85, 1.22] & 3 \\
Boxing & $99.0 \pm 0.1$ & $98.9 \pm 0.3$ & $99.0 \pm 0.1$ & 1.00 [1.00, 1.01] & 3 \\
Breakout & $131.9 \pm 9.0$ & $117.5 \pm 7.7$ & $124.6 \pm 8.1$ & 1.12 [0.96, 1.33] & 5 \\
Chopper Command & $3{,}688 \pm 123$ & $3{,}891 \pm 479$ & $3{,}813 \pm 230$ & 0.93 [0.72, 1.28] & 5 \\
Crazy Climber & $105{,}404 \pm 2{,}087$ & $103{,}048 \pm 4{,}949$ & $106{,}238 \pm 2{,}715$ & 1.03 [0.95, 1.14] & 3 \\
Freeway & $24.1 \pm 0.6$ & $23.1 \pm 1.9$ & $24.1 \pm 0.7$ & 1.04 [0.91, 1.19] & 3 \\
Frostbite & $300.8 \pm 5.9$ & $283.3 \pm 7.4$ & $298.6 \pm 9.5$ & 1.08 [1.02, 1.16] & 3 \\
Gopher & $1{,}816 \pm 357$ & $2{,}612 \pm 370$ & $1{,}642 \pm 319$ & 0.66 [0.40, 1.09] & 5 \\
Kangaroo & $4{,}912 \pm 562$ & $3{,}918 \pm 451$ & $5{,}384 \pm 1{,}016$ & 1.26 [0.97, 1.71] & 5 \\
Pong & $20.9 \pm 0.0$ & $21.0 \pm 0.0$ & $20.9 \pm 0.0$ & 1.00 [1.00, 1.00] & 3 \\
Private Eye$^{\ast}$ & $66.7 \pm 33.3$ & $66.7 \pm 33.3$ & -- & -- & 3 \\
Seaquest & $983.2 \pm 13.3$ & $969.4 \pm 6.1$ & $969.5 \pm 13.9$ & 1.02 [0.99, 1.04] & 5 \\
Up'n Down & $247{,}451 \pm 5{,}510$ & $248{,}931 \pm 5{,}054$ & $195{,}866 \pm 4{,}197$ & 0.99 [0.95, 1.04] & 3 \\
\midrule
\multicolumn{6}{@{}l}{\emph{12 conditional games (per-frame runtime inputs $u_t$ supplied by an emulator stepped with the same actions)}} \\
Alien & $1{,}972 \pm 171$ & $2{,}287 \pm 97$ & $2{,}024 \pm 196$ & 0.85 [0.68, 0.98] & 3 \\
Amidar & $371.9 \pm 60.2$ & $325.9 \pm 83.1$ & $370.2 \pm 60.0$ & 1.14 [0.74, 1.85] & 3 \\
Assault & $1{,}165 \pm 182$ & $1{,}530 \pm 265$ & $1{,}256 \pm 180$ & 0.72 [0.46, 1.19] & 3 \\
Battle Zone & $23{,}146 \pm 1{,}205$ & $25{,}802 \pm 931$ & $23{,}016 \pm 1{,}341$ & 0.89 [0.79, 0.99] & 3 \\
Demon Attack & $442.7 \pm 64.5$ & $538.0 \pm 35.8$ & $447.2 \pm 20.1$ & 0.75 [0.53, 1.03] & 3 \\
H.E.R.O. & $15{,}495 \pm 961$ & $14{,}291 \pm 332$ & $13{,}354 \pm 66$ & 1.09 [0.98, 1.22] & 3 \\
James Bond & $448.7 \pm 9.9$ & $497.9 \pm 49.1$ & $442.4 \pm 12.2$ & 0.90 [0.75, 1.04] & 3 \\
Krull & $7{,}689 \pm 369$ & $7{,}652 \pm 399$ & $7{,}817 \pm 443$ & 1.01 [0.88, 1.16] & 3 \\
Kung-Fu Master & $40{,}983 \pm 626$ & $38{,}182 \pm 2{,}068$ & $47{,}623 \pm 687$ & 1.07 [0.97, 1.16] & 3 \\
Ms.\ Pac-Man & $2{,}505 \pm 177$ & $2{,}578 \pm 268$ & $2{,}546 \pm 127$ & 0.97 [0.78, 1.23] & 3 \\
Q*bert & $13{,}816 \pm 1{,}024$ & $14{,}538 \pm 488$ & $13{,}141 \pm 943$ & 0.95 [0.82, 1.07] & 3 \\
Road Runner & $10{,}361 \pm 5{,}186$ & $9{,}446 \pm 3{,}670$ & $10{,}449 \pm 5{,}328$ & 1.10 [0.00, 2.84] & 3 \\
\midrule
Median (25 games) & -- & -- & -- & 1.01 [0.97, 1.03] & -- \\
\bottomrule
\end{tabular}
\caption{\textbf{Full 26-game state-input PPO returns} (\cref{sec:simuse}, \cref{app:tables}). \emph{WM-trained (ALE)} and \emph{ALE-trained (ALE)}: zero-shot ALE scores after 10M agent steps (40M frames) of training in the learned world vs.\ ALE; \emph{WM-trained (WM)}: return of the WM-trained agent evaluated inside the learned world. $^{\ast}$~\game{Private Eye} is omitted from ratios because neither arm reliably exceeds random play (24.9).}
\label{tab:ppo-all}
\end{table*}

\begin{table*}[t]
\centering
\scriptsize
\setlength{\tabcolsep}{4pt}
\resizebox{\textwidth}{!}{%
\begin{tabular}{@{}lcccccccccrr@{}}
\toprule
 & \multicolumn{2}{c}{State exact (/32)} & \multicolumn{2}{c}{Pixel-exact frames} & \multicolumn{1}{c}{$84{\times}84$ diff} & \multicolumn{2}{c}{Mean PPO score $\pm$ SE} & & & \multicolumn{2}{c}{RTX 5090 (h)} \\
\cmidrule(lr){2-3}\cmidrule(lr){4-5}\cmidrule(lr){7-8}\cmidrule(lr){11-12}
Game & ALE-ag & WM-ag & ALE-ag & WM-ag & (WM-ag) & WM-tr.\ (ALE) & ALE-tr.\ (ALE) & Ratio [95\% CI] & Seeds & WM+Ren & ALE \\
\midrule
Asterix & 31 & 31 & 0.991 & 0.996 & 0.00002 & $2{,}090 \pm 102$ & $2{,}151 \pm 46$ & 0.97 [0.86, 1.07] & 5 & 1.15 & 1.33 \\
Crazy Climber & 30 & 29 & 0.956 & 0.957 & 0.00026 & $89{,}655 \pm 1{,}625$ & $98{,}324 \pm 2{,}425$ & 0.90 [0.85, 0.96] & 5 & 2.21 & 0.64 \\
Frostbite & 32 & 32 & 0.999 & 1.000 & 0.00000 & $276.1 \pm 3.5$ & $277.6 \pm 4.0$ & 0.99 [0.96, 1.04] & 3 & 1.95 & 1.35 \\
Seaquest & 30 & 30 & 1.000 & 1.000 & 0.00000 & $893.6 \pm 1.9$ & $888.2 \pm 2.1$ & 1.01 [1.00, 1.01] & 3 & 1.10 & 0.77 \\
\bottomrule
\end{tabular}}
\caption{\textbf{Closed-loop rendering accuracy and pixel-input PPO for the four games of \cref{fig:teaser}} (\cref{app:render,app:tables}). \emph{State exact} and \emph{Pixel-exact frames}: 32 open-loop episodes driven by seed-0 ALE-trained and WM-trained pixel-PPO agents (share of agent steps with pixel-identical full-resolution max-pooled grayscale frames); \emph{$84\times 84$ diff}: mean fraction of differing agent input pixels. PPO agents train for 10M agent steps (40M frames; zero emulator steps) on rendered $84\times 84$ frames and are evaluated zero-shot on 64 ALE games/seed. \emph{Ratio} is above random play across all 3--5 seeds (\cref{fig:teaser}b plots 3-seed curves normalized by ALE's 10M raw score, reaching 92--100\%). Wall-clock times are matched seed-0 runs on 1$\times$ RTX 5090.}
\label{tab:pixel-ppo}
\end{table*}

\begin{table*}[t]
\centering
\footnotesize
\setlength{\tabcolsep}{6pt}
\begin{tabular}{@{}lrrrrrrrr@{}}
\toprule
 & & \multicolumn{4}{c}{Hard feedback (exact episodes of 32)} & \multicolumn{3}{c}{Soft feedback (of 32)} \\
\cmidrule(lr){3-6}\cmidrule(lr){7-9}
Game & Clean & $\sigma{=}0.2$ & $0.4$ & $0.6$ & $0.8$ & $\sigma{=}0$ & $0.4$ & $0.8$ \\
\midrule
Alien & 28 & 28 & 0 & 0 & 0 & 28 & 0 & 0 \\
Amidar & 25 & 25 & 25 & 24 & 17 & 25 & 25 & 10 \\
Assault & 31 & 31 & 18 & 0 & 0 & 31 & 14 & 0 \\
Asterix & 32 & 32 & 29 & 6 & 0 & 32 & 26 & 0 \\
Bank Heist & 31 & 31 & 27 & 1 & 0 & 31 & 29 & 0 \\
Boxing & 32 & 13 & 0 & 0 & 0 & 32 & 0 & 0 \\
Breakout & 32 & 32 & 16 & 0 & 0 & 32 & 10 & 0 \\
Chopper Command & 31 & 30 & 0 & 0 & 0 & 31 & 0 & 0 \\
Crazy Climber & 31 & 31 & 31 & 25 & 0 & 31 & 31 & 0 \\
Freeway & 32 & 32 & 30 & 1 & 0 & 32 & 32 & 0 \\
Frostbite & 31 & 31 & 31 & 5 & 0 & 31 & 31 & 0 \\
Gopher & 32 & 32 & 5 & 0 & 0 & 32 & 6 & 0 \\
H.E.R.O. & 32 & 32 & 31 & 15 & 1 & 32 & 31 & 0 \\
James Bond & 24 & 24 & 14 & 0 & 0 & 24 & 11 & 0 \\
Kangaroo & 32 & 32 & 32 & 16 & 3 & 32 & 32 & 2 \\
Krull & 32 & 32 & 26 & 0 & 0 & 32 & 29 & 0 \\
Kung-Fu Master & 31 & 30 & 30 & 23 & 6 & 31 & 29 & 8 \\
Ms.\ Pac-Man & 31 & 31 & 31 & 29 & 4 & 31 & 30 & 0 \\
Pong & 32 & 32 & 0 & 0 & 0 & 32 & 0 & 0 \\
Private Eye & 30 & 30 & 6 & 0 & 0 & 30 & 7 & 0 \\
Q*bert & 32 & 32 & 32 & 30 & 17 & 32 & 31 & 17 \\
Road Runner & 30 & 30 & 29 & 19 & 0 & 30 & 30 & 0 \\
Seaquest & 31 & 31 & 31 & 7 & 0 & 31 & 30 & 0 \\
Up'n Down & 32 & 29 & 0 & 0 & 0 & 32 & 0 & 0 \\
\bottomrule
\end{tabular}
\caption{\textbf{Closed-loop exact episodes (of 32, up to 8,192 frames) under per-step Gaussian embedding noise $\sigma$ across 24 \cref{tab:main} models (excluding multi-pass \game{Battle Zone} and \game{Demon Attack})} (\cref{app:noise}). \emph{Hard feedback}: $E[\hat{v}]$; \emph{Soft feedback}: $\mathrm{softmax}\cdot E$. Across all 24 models and $\sigma\in\{0.4,0.6,0.8\}$, the drift-free single-step flip proxy $\sum_{e=1}^{32}(1-f)^{L_e}$ correlates with hard-feedback survival at Pearson $r=0.96$.}
\label{tab:noise}
\end{table*}

\end{document}